%% file: _main_arxiv.tex
\documentclass[letterpaper]{article} 
\usepackage[draft]{aaai2027}  
\usepackage[hyphens]{url}  
\usepackage{graphicx} 
\usepackage{natbib}  
\usepackage{caption} 
\usepackage{algorithm}
\usepackage{algorithmic}

\usepackage{newfloat}
\usepackage{listings}
\DeclareCaptionStyle{ruled}{labelfont=normalfont,labelsep=colon,strut=off} 
\floatstyle{ruled}
\newfloat{listing}{tb}{lst}{}
\floatname{listing}{Listing}

\usepackage{booktabs}

\title{
    Can We Linearize Transformers without Training?\\
    An Analysis of Random Feature Approximation for Attention Maps}
\author {
    Hikari Otsuka\textsuperscript{\rm 1}\equalcontrib\corresponding,
    Daiki Chijiwa\textsuperscript{\rm 2}\equalcontrib, \\
    Daichi Fujiki\textsuperscript{\rm 1},
    Susumu Takeuchi\textsuperscript{\rm 2},
    Masato Motomura\textsuperscript{\rm 1}
}
\affiliations {
    \textsuperscript{\rm 1}Institute of Science Tokyo\\
    \textsuperscript{\rm 2}NTT, Inc.\\
    otsuka.hikari@artic.iir.isct.ac.jp
}

\usepackage{mathtools}
\usepackage{amsthm}
\usepackage{cleveref}
\usepackage{amssymb}
\usepackage{graphicx}
\usepackage{multirow}

\theoremstyle{plain}
\newtheorem{theorem}{Theorem}
\newtheorem{lemma}{Lemma}
\newtheorem{corollary}{Corollary}
\newtheorem{assumption}{Assumption}

\theoremstyle{definition}

\newtheorem*{example*}{Example}

\theoremstyle{remark}

\newtheorem*{remark*}{Remark}

\crefname{theorem}{theorem}{theorems}
\Crefname{theorem}{Theorem}{Theorems}

\crefname{lemma}{lemma}{lemmas}
\Crefname{lemma}{Lemma}{Lemmas}

\crefname{corollary}{corollary}{corollaries}
\Crefname{corollary}{Corollary}{Corollaries}

\crefname{assumption}{assumption}{assumptions}
\Crefname{assumption}{Assumption}{Assumptions}

\crefname{definition}{definition}{definitions}
\Crefname{definition}{Definition}{Definitions}

\crefname{example}{example}{examples}
\Crefname{example}{Example}{Examples}

\crefname{remark}{remark}{remarks}
\Crefname{remark}{Remark}{Remarks}

\usepackage{subcaption}
\usepackage{custom_commands}
\camerareadyfalse
\def\bm#1{\boldsymbol{#1}}
\allowdisplaybreaks
\begin{document}

\maketitle

\begin{abstract}
    \input{0_abstract}
\end{abstract}


\input{1_introduction}

\input{2_preliminaries}
\input{3_proposed_method}
\input{4_experiment}
\input{5_related_works}
\input{a_2_limitations}
\input{6_conclusion}

\input{7_acknowledgments}

\input{8_statements}

\bibliography{references}

\onecolumn
\appendix
\crefalias{section}{appendix}

\input{a_0_proofs_1_column}
\input{a_1_experimental_settings}
\input{a_3_additional_experiments}

\end{document}

%% file: 0_abstract.tex
Linearizing causal softmax attention using random features (RFs) is a promising approach for reducing the computational and memory costs that grow with sequence length in autoregressive models.
Since RF approximation replaces the exponential kernel with an inner product of random feature maps without modifying pretrained model parameters, it can in principle enable \textit{training-free} attention linearization.
Nevertheless, existing RF-based linearization methods have struggled to preserve pretrained model performance without additional training.
To understand this gap, we theoretically analyze the limitations of approximating the exponential kernel in softmax attention with RFs.
We prove that unbiased RF-based linearization suffers from unavoidable kernel-approximation errors that grow exponentially, even under practical input configurations. 
Furthermore, we empirically validate our theoretical results and investigate how kernel-approximation errors affect downstream task performance in training-free linearization. 
We find that a small number of unbiased RF-based kernel approximations with large errors can substantially contribute to downstream performance degradation.

%% file: 1_introduction.tex
\section{Introduction}
    Transformers~\citep{attention_is_all_you_need}, and in particular the decoder-only architectures~\citep{gpt2}, form the foundation of modern large language models (LLMs).
    A key component behind their success is causal softmax attention, which enables flexible interactions among input vectors known as \textit{queries}, \textit{keys}, and \textit{values}.
    Although this mechanism contributes to model expressiveness, it requires storing all past keys and values as a key--value (KV) cache for efficient autoregressive decoding~\citep{deepspeed_inference}.
    Its memory footprint grows linearly with the input sequence length, creating a major bottleneck in modern decoder-only Transformers.
    
\begin{figure*}[t]
        \centering
        \includegraphics[width=0.95\textwidth]{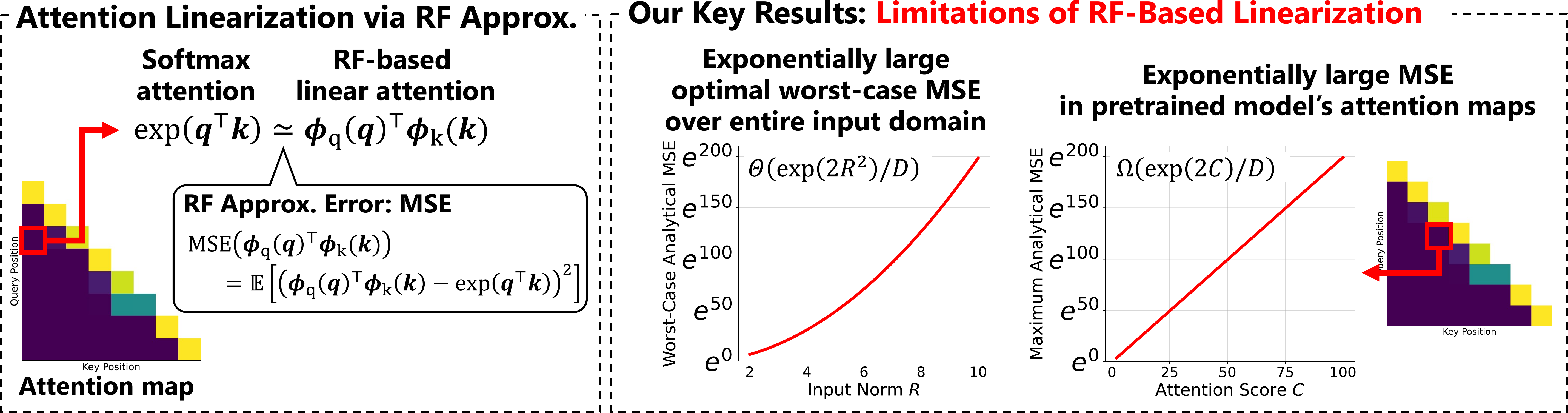}
        \caption{
            Overview of RF-based attention linearization and our theoretical results.
            (\textit{Left}) The exponential kernel in softmax attention is approximated by the inner product of query and key RF maps, with approximation error measured by mean-squared error (MSE).
            (\textit{Right}) We prove that, among unbiased RF constructions, the optimal worst-case kernel-approximation MSE grows exponentially with the square of the input norm bound.
            We also establish an exponential lower bound on the maximum kernel-approximation MSE under certain input configurations observed in pretrained LLMs.
        }
        \label{fig:outline}
    \end{figure*}

    Linearizing causal softmax attention via random features (RFs;~\citealp{rff}), in particular using unbiased RF constructions, is a promising approach to addressing this bottleneck.
    As shown in the left panel of \Cref{fig:outline}, the core idea is to approximate the exponential kernel used in softmax attention by the inner product of two random feature maps. 
    Due to the linearity of the inner product, this approximation allows us to combine multiple key and value vectors into a single matrix, making the memory footprint constant rather than linear in the sequence length.

    Since an RF approximation in principle does not require additional tuning of the model's parameters, we can linearize a given pretrained model by RFs in a plug-and-play manner without any training.
    Nevertheless, existing unbiased RF-based linearizations actually require enough training to avoid a substantial drop in accuracy~\citep{rfa,dijiang,darkformer}.
    Although \citet{exact_conversion} proposed a training-free hybrid decoding approach that linearizes only the attention computation for prefix tokens by unbiased RFs, it has empirically succeeded only in a limited range of settings.
    Therefore, existing unbiased RF constructions have struggled to achieve practical performance in a training-free manner.
    These empirical observations motivate a more fundamental question:
    \textit{Can we construct unbiased RFs that are accurate enough to eliminate the need for additional training?}

    In this paper, we theoretically analyze the limitations of the training-free RF-based linearization, as illustrated in the right panel of \Cref{fig:outline}.
    We first establish a general limitation in unbiased RF approximation methods for the exponential kernel.
    Specifically, for any unbiased RF construction, we prove that the worst-case kernel-approximation error over the entire input domain grows exponentially as the input norm increases, which means that there exists no unbiased RF method that achieves sub-exponential approximation error uniformly.
    Moreover, beyond the general worst-case analysis, we further analyze the approximation error under input configurations occurring in practical LLMs.
    Specifically, we prove that, for certain (but often observed in practice) input configurations, the exponential approximation error remains unavoidable in approximating the entire attention map.
    In other words, no unbiased RF construction can keep the approximation errors small for all query--key pairs in the attention map simultaneously.

    Furthremore, we empirically validate our theoretical results and investigate the practical impact of RF approximation errors on downstream performance.
    For theoretical validation, we observe exponential growth in the maximum kernel-approximation error consistent with our theoretical bounds, both on synthetic inputs and in attention maps of real-world pretrained LLMs.
    In downstream experiments, we find that the degraded accuracy after linearization can recover to the level before linearization if just a small fraction of query--key pairs with large kernel-approximation errors are reverted to the exact ones from the linearized ones.
    This finding shows that the large kernel-approximation error predicted by our theory is a fundamental obstacle to training-free RF-based linearization, suggesting selective exact kernel computation as a promising way to overcome this limitation.

    \paragraph{Notation:}
        In this paper, scalars, vectors, and matrices are denoted by lowercase, bold lowercase, and bold uppercase letters, respectively. 
        Unless a subscript specifies otherwise, $\|\cdot\|$ denotes the Euclidean and spectral norms for vectors and matrices, respectively.
        Layer--head labels of the form L$x$H$y$ denote the zero-based layer index $x$ and head index $y$.

%% file: 2_preliminaries.tex
\section{Preliminaries}
    This section provides an overview of causal softmax attention, RF approximation, and attention linearization via RFs.
    Furthermore, we introduce a hybrid decoding approach, a form of training-free linearization.

    \subsection{Softmax Attention Mechanism}
            Let $\bm{q}_i,\bm{k}_i,\bm{v}_i\in\mathbb{R}^d$ denote the query, key, and value vectors at position $i$.
            In a sequence of length $L$, causal softmax attention computes the output at each position $i\in\{1,\ldots,L\}$ as
            \begin{gather*}
                \bm{o}_i
                =
                \frac{
                    \sum_{j\le i} k(\bm{q}_i,\bm{k}_j)\bm{v}_j
                }{
                    \sum_{j\le i} k(\bm{q}_i,\bm{k}_j)
                },\\
                k(\bm{q}_i,\bm{k}_j)
                :=
                \exp(s_{ij}),
                \qquad
                s_{ij}:=\bm{q}_i^\top\bm{k}_j.
            \end{gather*}
            Here, $k(\cdot,\cdot)$ is the exponential kernel, and $s_{ij}$ is the attention score.
            In the standard scaled dot-product attention mechanism~\citep{attention_is_all_you_need}, the score includes a factor $d^{-1/2}$. We absorb this scaling factor into the query and key vectors throughout this paper as an equivalent reparameterization.

            In autoregressive inference, a softmax-attention model typically stores the $L$ past keys and values as a key--value (KV) cache, requiring $O(Ld)$ memory.
            With this cache, the model only needs to evaluate the exponential kernel between the latest query and the $L$ cached keys; nevertheless, the computational cost remains $O(Ld)$. 
            These computational and memory costs, both of which grow linearly with the sequence length, constitute a major limitation of softmax attention and make it a bottleneck in modern Transformer architectures.

    \subsection{Attention Linearization via Random Features}
        \paragraph{Random Features.}
        Random features (RFs) provide a standard approach to constructing the separable feature maps for the exponential kernel~\citep{rff,performer}.
        An unbiased RF construction for the exponential kernel specifies a sampling distribution $p$ for $\omega$ and $D$-dimensional feature functions $\bm{f}(\cdot;\omega),\bm{g}(\cdot;\omega)\colon\mathbb{R}^d\to\mathbb{R}^D$ satisfying
        \begin{equation}
            k(\bm{q},\bm{k})
            =
            \mathbb{E}_{\omega\sim p}
            \left[
                \bm{f}(\bm{q};\omega)^\top
                \bm{g}(\bm{k};\omega)
            \right].
            \label{eq:rf_unbiased_identity}
        \end{equation}
        To obtain a finite-dimensional RF approximation, the expectation in \Cref{eq:rf_unbiased_identity} is estimated by Monte Carlo (MC) sampling.
        Given i.i.d. samples $\omega_1,\ldots,\omega_m\sim p$, the MC estimator $\hat{k}_m$ is
        \begin{align}
            \hat{k}_m(\bm{q}_i,\bm{k}_j)
            &:=
            \frac{1}{m}
            \sum_{l=1}^{m}
            z_{ij}(\omega_l),\notag\\
            z_{ij}(\omega)
            &:=
            \bm{f}(\bm{q}_i;\omega)^\top
            \bm{g}(\bm{k}_j;\omega).\notag
        \end{align}
        The MC samples define finite feature maps whose inner product equals $\hat{k}_m$:
        \begin{gather*}
            \hat{k}_m(\bm{q}_i,\bm{k}_j)
            =
            \bm{\phi}_{\mathrm q}(\bm{q}_i)^\top
            \bm{\phi}_{\mathrm k}(\bm{k}_j),\\
            \begin{aligned}
                \bm{\phi}_{\mathrm q}(\bm{q}_i)
                &=
                \frac{1}{\sqrt m}
                \left[
                    \bm{f}(\bm{q}_i;\omega_1)^\top
                    \cdots
                    \bm{f}(\bm{q}_i;\omega_m)^\top
                \right]^\top
                \in\mathbb{R}^{mD},\\
                \bm{\phi}_{\mathrm k}(\bm{k}_j)
                &=
                \frac{1}{\sqrt m}
                \left[
                    \bm{g}(\bm{k}_j;\omega_1)^\top
                    \cdots
                    \bm{g}(\bm{k}_j;\omega_m)^\top
                \right]^\top
                \in\mathbb{R}^{mD}.
            \end{aligned}
        \end{gather*}

        A standard measure of the RF approximation error is the mean-squared error (MSE).
        Since $\hat{k}_m$ is unbiased (from \Cref{eq:rf_unbiased_identity}), its MSE equals the single-sample variance divided by $m$:
        \begin{align}
            &\mse_m\left(\hat{k}_m(\bm{q}_i,\bm{k}_j)\right) \notag\\
            &\qquad:=
            \mathbb{E}_{\omega_1,\ldots,\omega_m}\!
            \left[
                \left(
                    \hat{k}_m(\bm{q}_i,\bm{k}_j)
                    -
                    k(\bm{q}_i,\bm{k}_j)
                \right)^2
            \right]
            \notag\\
            &\qquad=
            \frac{1}{m}
            \mathbb{V}_{\omega}\!
            \left[
                z_{ij}(\omega)
            \right].
            \label{eq:rf_mse_variance}
        \end{align}
        Therefore, improving the approximation quality requires an RF construction with lower variance, and existing studies focus on designing such RF constructions~\citep{performer,chefs_random_table,DERF}.

        \paragraph{Linear attention.}
            Linear attention reduces the sequence-length dependence inherent in the softmax attention mechanism by replacing the exponential kernel with a query--key separable approximation~\citep{linear_attention}.
            Here, we introduce linearized attention via RF approximation.
            RF-based linear attention replaces the exponential kernel $k(\bm{q}, \bm{k})$ with the MC estimator $\hat{k}_m(\bm{q}, \bm{k})$.
            The corresponding approximate attention output is given by
            \begin{equation*}
                \hat{\bm{o}}_i
                :=
                \frac{
                    \sum_{j\le i}\hat{k}_m(\bm{q}_i,\bm{k}_j)\bm{v}_j
                }{
                    \sum_{j\le i}\hat{k}_m(\bm{q}_i,\bm{k}_j)
                }.
            \end{equation*}
            Because the kernel approximation is separable in the query and key, linear attention can summarize the keys and values up to position $i$ in recurrent states:
            \begin{gather*}
                \hat{\bm{o}}_i
                =
                \frac{\bm{B}_i^\top\bm{\phi}_{\mathrm q}(\bm{q}_i)}
                {\bm{b}_i^\top\bm{\phi}_{\mathrm q}(\bm{q}_i)},\\
                \bm{B}_i
                :=
                \sum\nolimits_{j\le i}\bm{\phi}_{\mathrm k}(\bm{k}_j)\bm{v}_j^\top
                ,\quad
                \bm{b}_i
                :=
                \sum\nolimits_{j\le i}\bm{\phi}_{\mathrm k}(\bm{k}_j).
            \end{gather*}
            Linear attention then updates these summaries recurrently as new tokens arrive:
            \begin{equation*}
                \bm{B}_i
                =
                \bm{B}_{i-1}
                +
                \bm{\phi}_{\mathrm k}(\bm{k}_i)\bm{v}_i^\top,
                \qquad
                \bm{b}_i
                =
                \bm{b}_{i-1}
                +
                \bm{\phi}_{\mathrm k}(\bm{k}_i).
            \end{equation*}
            In autoregressive inference, linear attention requires $O(mDd)$ computation to produce the output for each incoming query and $O(mDd)$ memory to store the recurrent state. 
            Therefore, when the sequence length exceeds the feature-map dimension (\ie, when $mD \ll L$), attention linearization replaces the $O(Ld)$ computational cost of softmax attention and the $O(Ld)$ memory cost of the KV cache with costs that are independent of $L$.

    \subsection{Training-Free Hybrid Decoding}\label{subsec:hybrid_decoding}
        \citet{exact_conversion} proposed a hybrid decoding method that linearizes part of the softmax attention process.
        This method divides the input sequence into prefix tokens (\aka~the prompt) and suffix tokens, and uses RF to linearize only the operations on the prefix tokens.
        For a prefix of length $L'$, the softmax output can be decomposed into prefix sums over $j\le L'$ and suffix sums over $L'<j\le i$:
        \begin{equation*}
            \bm{o}_i
            =
            \frac{
                \sum_{j\le L'}k(\bm{q}_i,\bm{k}_j)\bm{v}_j
                +
                \sum_{L'<j\le i}k(\bm{q}_i,\bm{k}_j)\bm{v}_j
            }{
                \sum_{j\le L'}k(\bm{q}_i,\bm{k}_j)
                +
                \sum_{L'<j\le i}k(\bm{q}_i,\bm{k}_j)
            }.
        \end{equation*}
        Given an RF construction, the corresponding finite feature maps define the prefix states as follows:
        \begin{equation*}
            \bm{B}_{L'}
            :=
            \sum\nolimits_{j\le L'}
            \bm{\phi}_{\mathrm k}(\bm{k}_j)\bm{v}_j^\top,
            \qquad
            \bm{b}_{L'}
            :=
            \sum\nolimits_{j\le L'}
            \bm{\phi}_{\mathrm k}(\bm{k}_j).
        \end{equation*}
        Using these states, the converted output is
        \begin{equation*}
            \hat{\bm{o}}_i
            =
            \frac{
                \bm{B}_{L'}^\top\bm{\phi}_{\mathrm q}(\bm{q}_i)
                +
                \sum_{L'<j\le i}k(\bm{q}_i,\bm{k}_j)\bm{v}_j
            }{
                \bm{b}_{L'}^\top\bm{\phi}_{\mathrm q}(\bm{q}_i)
                +
                \sum_{L'<j\le i}k(\bm{q}_i,\bm{k}_j)
            }.
            \label{eq:training_free_conversion}
        \end{equation*}
        This linearization process is performed only once, after which all newly generated tokens are treated as suffix tokens.
        Consequently, for next-token prediction at sequence length $L$, hybrid decoding reduces the computational cost from $O(Ld)$ to $O\left(mDd + (L-L')d\right)$.
        Furthermore, this method applies the RF-based linearization in a training-free manner without requiring any model finetuning; thus, the output can accurately approximate the exact softmax-attention output when the given RF construction provides a low-error kernel estimate.

%% file: 3_proposed_method.tex
\section{Theoretical Results}\label{sec:main_theorem}

    This section investigates the limitations of attention linearization using RFs.
    For simplicity, we set the number of MC samples $m$ to $1$ and omit the subscript for $m$.
    All proofs are given in \AppCref{sec:proofs_app}.

    \subsection{Fundamental Limitation of RF Constructions for the Exponential Kernel}\label{subsec:kernel-level-variance}
        This subsection establishes an inherent limitation of RF approximation for the exponential kernel.
        Specifically, over the entire bounded input domain, we show the optimal order of the worst-case MSE among all unbiased RF constructions.

        As a preliminary step, we first prove a general lower bound for finite query--key pairs.
        Consider queries $\bm{q}_1,\ldots,\bm{q}_n$ and keys $\bm{k}_1,\ldots,\bm{k}_n$, and let $\bm{K}=(k(\bm{q}_i,\bm{k}_j))_{i,j=1}^n\in\mathbb{R}^{n\times n}$ be the corresponding exponential-kernel matrix.
        The following lemma gives a lower bound on the maximum approximation error over these query--key pairs for any unbiased $D$-dimensional RF construction.
        \begin{lemma}\label{lem:variance-lower-bound}
            For any choice of $\bm{f}$, $\bm{g}$, and $p$ satisfying \Cref{eq:rf_unbiased_identity} with finite second moments,
            \begin{equation*}
                \max_{1\le i,j\le n}
                \mse
                \left(
                    \hat{k}\left(\bm{q}_i, \bm{k}_j \right)
                \right)
                \ge
                \frac{1}{n^2}
                \left(
                    \frac{\|\bm{K}\|_*^2}{D}
                    -
                    \|\bm{K}\|_F^2
                \right),
            \end{equation*}
            where $\|\cdot\|_*$ and $\|\cdot\|_F$ are the nuclear and Frobenius norms, respectively.
        \end{lemma}
        \Cref{lem:variance-lower-bound} shows that the maximum MSE is large when the nuclear norm of the kernel matrix is sufficiently large relative to its Frobenius norm.
        The nuclear and Frobenius norms of $\bm{K}$ are the $\ell_1$ and $\ell_2$ norms of its singular values as a vector, respectively.
        Therefore, this lower bound indicates that, when the singular values of $\bm{K}$ are non-negligible and comparable in magnitude, the RF estimator for at least one query--key pair must have large approximation error.

        We then investigate the behavior of the worst-case MSE over bounded inputs (\ie, $\|\bm{q}\|,\|\bm{k}\|\le R$) as the input norm bound grows.
        By leveraging \Cref{lem:variance-lower-bound}, we derive the optimal order of the worst-case MSE, which is independent of any RF construction:
        \begin{theorem}\label{thm:minimax-variance}
            Let
            \begin{align*}
                \mathcal{V}_{d,D}(R)
                &:=
                \inf_{\bm{f},\,\bm{g},\,p}
                \sup_{\|\bm{q}\|, \|\bm{k}\|\le R}
                \mse
                \left(
                    \hat{k}\left(\bm{q}, \bm{k} \right)
                \right),
            \end{align*}
            where the infimum is taken over all choices of $\bm{f}$, $\bm{g}$, and $p$ satisfying \Cref{eq:rf_unbiased_identity} with finite second moments.
            If $d\ge D$ and $R^2\ge \frac{1}{2}\log(4D)$
            \footnote{
                The assumptions of the theorem are mild.
                First, the condition $d \ge D$ is typically satisfied because existing RF constructions use $D=1$ or $D=2$, whereas the dimension $d$ of the queries and keys is generally larger than $2$.
                Second, given these typical values of $D$, the lower bound $\frac{1}{2}\log(4D)$ on $R^2$ is relatively small. Furthermore, since the theorem investigates the behavior of the worst-case MSE for moderately large input norms, imposing such a mild lower bound on $R$ does not restrict its scope.
                }, then
            \begin{equation*}
                \frac{1}{4}\frac{\exp(2R^2)}{D} \le \mathcal{V}_{d,D}(R)
                \le
                4\frac{\exp(2R^2)}{D}.
            \end{equation*}
            In particular,
            \begin{equation*}
                \mathcal{V}_{d,D}(R)
                =
                \Theta\left(
                    \frac{\exp(2R^2)}{D}
                \right).
            \end{equation*}
        \end{theorem}
        \paragraph{Proof Sketch of \Cref{thm:minimax-variance}.}
            The upper bound is achieved by a variant of trigonometric RF (TrigRF)~\citep{rff} with $D$ independent feature coordinates.
            On the other hand, \Cref{lem:variance-lower-bound} allows us to derive the lower bound by constructing bounded query and key vectors whose kernel matrix has many comparable singular values.
            Combining these bounds gives the exponential minimax order.
        
        \Cref{thm:minimax-variance} shows that the optimal worst-case MSE over unbiased RF constructions for the exponential kernel is exponential in the input norm.
        In other words, no matter how the RF construction is designed, this exponential growth in the worst-case approximation error is unavoidable.

    \begin{example*}
        We confirm this exponential worst-case growth for a specific RF construction.
        Consider Positive RF (PosRF), which is a widely used RF construction for linear attention~\citep{performer}.
        PosRF samples $\omega$ from $p=\mathcal{N}(\bm{0},\bm{I}_d)$ and uses the feature functions
                \begin{align*}
            f(\bm{x};\omega)
            =
            g(\bm{x};\omega)
            &=
            \exp\left(
                \omega^\top\bm{x}
                -
                \frac{\|\bm{x}\|^2}{2}
            \right).
        \end{align*}
        The corresponding RF estimator satisfies \Cref{eq:rf_unbiased_identity}, and its MSE is $\exp\left(2\bm{q}^\top\bm{k}\right)\left(\exp\left(\|\bm{q}+\bm{k}\|^2\right)-1\right).$
        For $\|\bm{q}\|,\|\bm{k}\|\le R$, the error is maximized when $\bm{q}=\bm{k}$ and $\|\bm{q}\|=R$. Thus, the worst-case error of PosRF has exponential order $\Theta(\exp(6R^2))$, as expected from \Cref{thm:minimax-variance}.
    \end{example*}

    \subsection{Structural Limitation of RF Approximation \mbox{for Attention Maps}}\label{subsec:attention-map-variance}
        \Cref{subsec:kernel-level-variance} established a general kernel-level limitation over the entire bounded input domain.
        We next analyze RF approximation errors under input configurations observed in pretrained LLMs.

\begin{figure}[t]
    \centering
    \includegraphics[width=0.72\columnwidth]{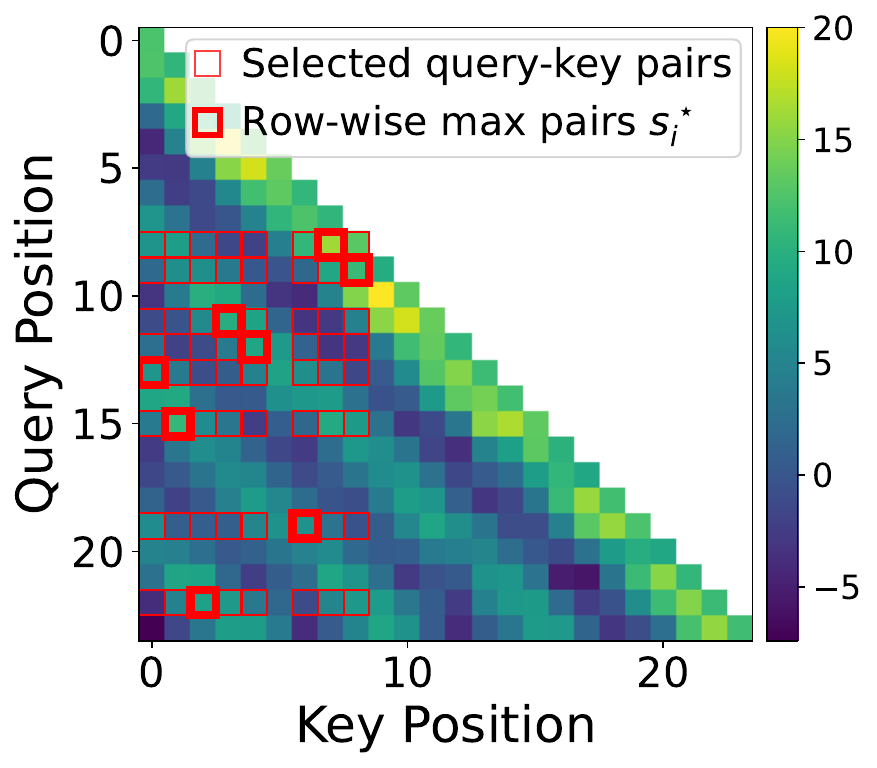}
    \caption{
        Example of an attention-score map containing an $n=8$ submatrix satisfying the assumption of \Cref{thm:attention-map-variance}.
        The map is from L0H1 of Qwen3-8B on WikiText-2, and the red boxes mark the submatrix.
    }
    \label{fig:attention_structure_example}
\end{figure}

        Consider the attention map of causal softmax attention. 
        We select $n \ge 2$ query positions and $n$ key positions such that the largest selected key index does not exceed the smallest selected query index. 
        This condition ensures that none of the corresponding query--key pairs is affected by the causal mask. 
        We then relabel the queries and keys at the selected positions as $\bm{q}_1,\dots,\bm{q}_n$ and $\bm{k}_1,\dots,\bm{k}_n$, respectively.
        For these selected queries and keys, we assume that the maximum attention score in each row occurs in a distinct key column:
        \begin{assumption}\label{ass:distinct-maximizing-columns}
            There exists a permutation $\pi$ of $\{1,\ldots,n\}$ such that
            $s_i^\star
                :=
                s_{i,\pi(i)}
                =
                \max_{1\le j\le n}s_{ij}
                 $ for all $1\le i\le n$.
            Since $\pi$ is a permutation, the corresponding key columns are pairwise distinct, \ie, $\pi(i)\ne\pi(i')$ for all $i\ne i'$.
        \end{assumption}
        This input assumption occurs in attention-score maps of pretrained LLMs.
        One example is the slash-line pattern, which has been observed across multiple LLMs~\citep{flexprefill,slash_pattern}.
        When multiple slash lines are present, large scores appear at several query positions in each key column, and these positions shift across columns.
        Then, we can select queries and keys from these lines to form a submatrix whose row-wise maxima $s_i^\star$ occupy distinct key columns.
        \Cref{fig:attention_structure_example} shows one such example in the L0H1 attention-score map of Qwen3-8B~\citep{qwen3} on WikiText-2~\citep{wikitext}.
        The red boxes mark an $n=8$ submatrix with this score structure, and the thick boxes mark the row-wise maximum scores $s_i^\star$ along the slash-line patterns.
        These maxima occupy distinct key columns; thus, the submatrix satisfies \Cref{ass:distinct-maximizing-columns}.

        If an attention map contains queries and keys that satisfy this assumption, then by applying \Cref{lem:variance-lower-bound}, we obtain an MSE lower bound for at least one entry in that attention map:
        \begin{theorem}\label{thm:attention-map-variance}
            Define the minimum row-wise maximum score and the minimum score margin by
            \begin{equation*}
                C
                :=
                \min_{1\le i\le n}s_i^\star,
                \qquad
                \delta
                :=
                \min_{1\le i\le n,~j\ne\pi(i)}
                \left(s_i^\star-s_{ij}\right).
            \end{equation*}
            Then, under the above assumption, every unbiased RF construction $(\bm{f},\bm{g},p)$ with finite second moments satisfies
            \begin{align*}
                &\max_{1\le i,j\le n}
                \mse
                \left(
                    \hat{k}\left(\bm{q}_i, \bm{k}_j \right)
                \right)
                \\
                &\qquad
                \ge
                \exp(2C)
                \left(
                    \frac{1}{D}
                    -
                    \frac{1+(n-1)e^{-2\delta}}{n}
                \right).
            \end{align*}
        \end{theorem}        
        In particular, by selecting $n\ge 4D$ queries and $n$ keys whose score margin $\delta$ is sufficiently large, we obtain a lower bound on the maximum approximation error that is exponential in $C$:
        \begin{corollary}\label{cor:attention-map-variance}
            Under the conditions of \Cref{thm:attention-map-variance}, if $n\ge 4D$ and $\delta \ge \frac{1}{2}\log(4D)$, then
            \begin{equation*}
                \max_{1\le i,j\le n}
                \mse
                \left(
                    \hat{k}\left(\bm{q}_i, \bm{k}_j \right)
                \right)
                =
                \Omega\left(
                    \frac{\exp(2C)}{D}
                \right).
            \end{equation*}
        \end{corollary}
        Thus, under the assumed attention map with a sufficiently large margin, an exponentially large error is unavoidable for at least one query--key pair in the attention map, regardless of the unbiased RF construction.

        \paragraph{Proof Sketch of \Cref{thm:attention-map-variance}.}
            We normalize each row $i$ of the corresponding exponential-kernel matrix by $\exp(s_i^\star)$ and reorder the columns so that column $\pi(i)$ becomes column $i$.
            The resulting kernel matrix has unit diagonal entries and off-diagonal entries at most $\exp(-\delta)$.
            This matrix approaches the identity matrix as $\delta$ increases, and all of its singular values become close to one.
            Then, applying \Cref{lem:variance-lower-bound} to the normalized matrix gives the lower bound.
    
%% file: 4_experiment.tex
\section{Experimental Results}
    This section validates our theoretical results and investigates the practical implications of RF approximation errors.
    \subsection{Experimental Settings}
        We use a synthetic query--key dataset to evaluate \Cref{thm:minimax-variance} and WikiText-2~\citep{wikitext} for the remaining experiments.
        The synthetic dataset consists of two-dimensional query--key pairs whose norms are bounded by a radius parameter $R$.
        The downstream evaluation uses three question answering benchmarks: MMLU~\citep{mmlu}, BoolQ~\citep{boolq}, and CommonsenseQA~\citep{commonsenseqa}.
        For experiments using pretrained models, we employ Qwen3 models~\citep{qwen3}.

        We adopt four RF constructions: TrigRF, PosRF, GERF, and ADERF~\citep{rff,performer,chefs_random_table,DERF}.
        TrigRF uses trigonometric feature functions, whereas PosRF uses exponential feature functions.
        GERF and ADERF use parameterized exponential feature functions: GERF enforces $\bm{f}=\bm{g}$, whereas ADERF parameterizes $\bm{f}$ and $\bm{g}$ separately.
        All four RF constructions use $D=1$.
        TrigRF and PosRF also have variance-reduced $D=2$ variants based on symmetric feature pairs, denoted by S-TrigRF and S-PosRF, respectively.
        The optimal parameters of GERF and ADERF are given in closed form, and we fit them using data separate from the evaluation data.
        For comparisons with a $D=2$ bound, we represent GERF and ADERF in an equivalent $D=2$ form without changing their estimators or approximation errors.
        We set the number of MC samples to $m=1$ and set it to $m=128$ only for the downstream evaluation in \Cref{subsec:downstream_evaluation}.
        Further details are provided in \AppCref{sec:experimental-details}.

    \subsection{Empirical Verification of Theoretical Results}\label{subsec:empirical_varification}
        \paragraph{Exponential Growth of Worst-Case Approximation Error.}
            \begin{figure}[t]
                \centering
                \includegraphics[width=0.85\columnwidth]{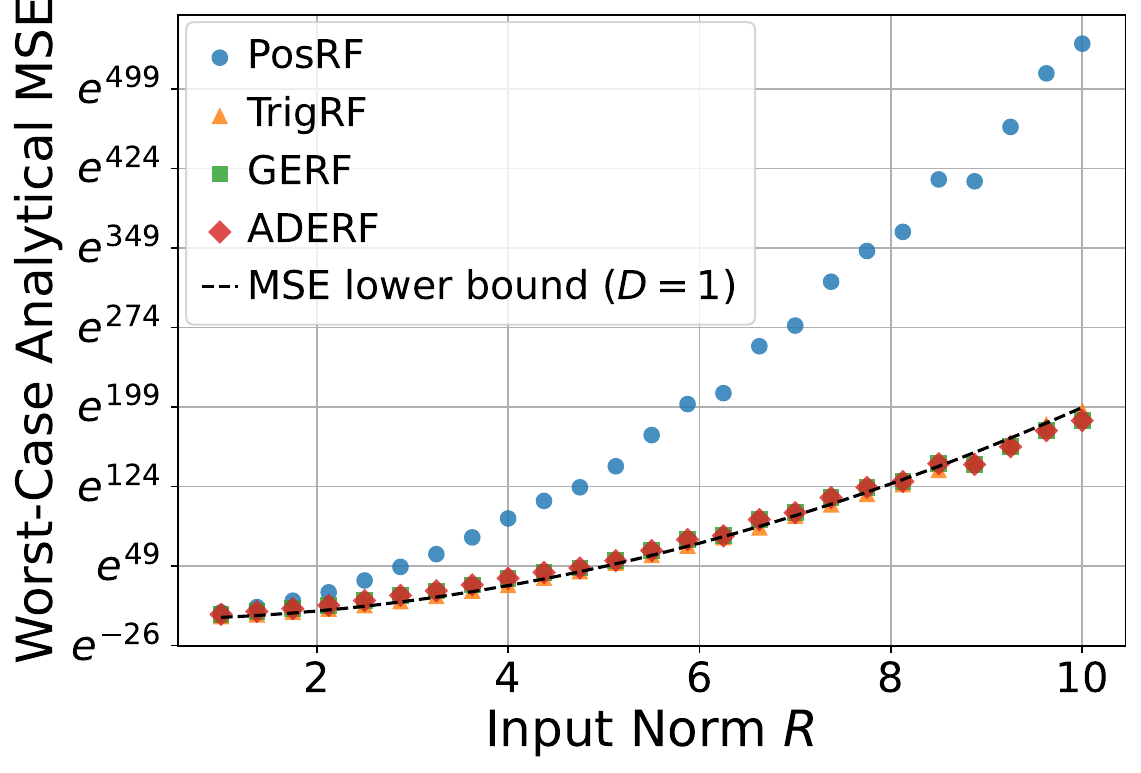}
                \caption{
                    Synthetic verification of the minimax worst-case MSE lower bound in \Cref{thm:minimax-variance}.
                    None of the evaluated RF constructions consistently achieves a maximum MSE below this lower bound, as implied by \Cref{thm:minimax-variance}.
                }
                \label{fig:minimax_synthetic}
            \end{figure}
            \Cref{fig:minimax_synthetic} shows the maximum approximation error of each RF construction.
            Each point at $R$ is computed in three steps: 1) sample multiple query--key pairs satisfying $\|\bm{q}\|,\|\bm{k}\|\le R$; 2) compute the analytical MSE of the RF estimator for each pair; and 3) report the maximum.
            None of the evaluated RF constructions avoids the exponential growth indicated by the lower-bound curve.
            In particular, although the parameters of GERF and ADERF are optimized, their maximum errors still closely track the lower-bound curve.
            These results support the lower bound on the worst-case error established in \Cref{thm:minimax-variance}.

        \paragraph{Maximum Approximation Error for Attention Map.}

            \begin{figure*}[t]
                \centering

                \includegraphics[width=0.7\textwidth]{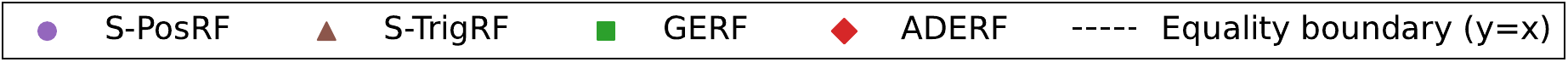}

                \vspace{0.25ex}

                \begin{minipage}[t]{0.33\textwidth}
                    \centering

                    \begin{subfigure}[t]{\linewidth}
                        \centering
                        \includegraphics[width=\linewidth]{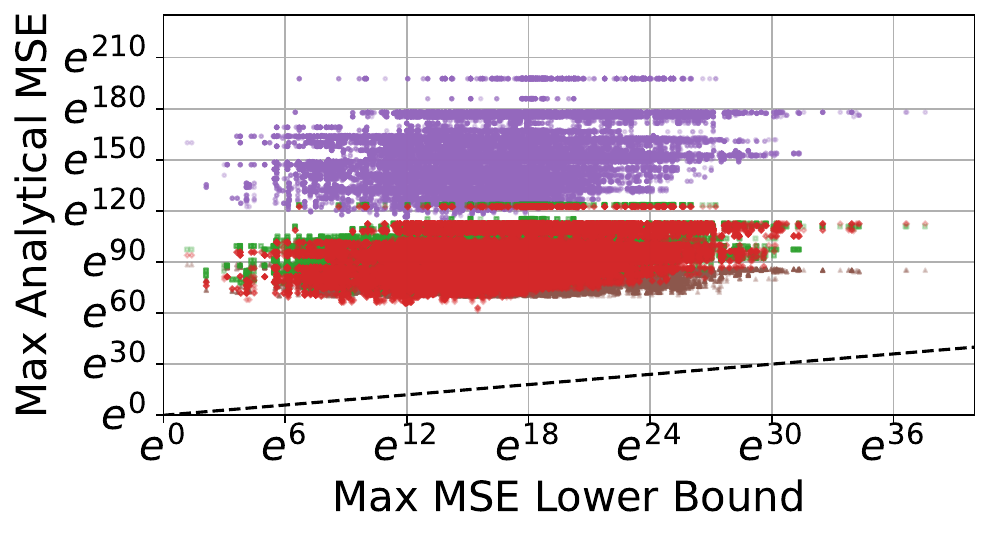}
                        \caption{L13H13 of Qwen3-4B}
                        \vspace{2ex}
                        \label{fig:main-a}
                    \end{subfigure}
                    
                    \begin{subfigure}[t]{\linewidth}
                        \centering
                        \includegraphics[width=\linewidth]{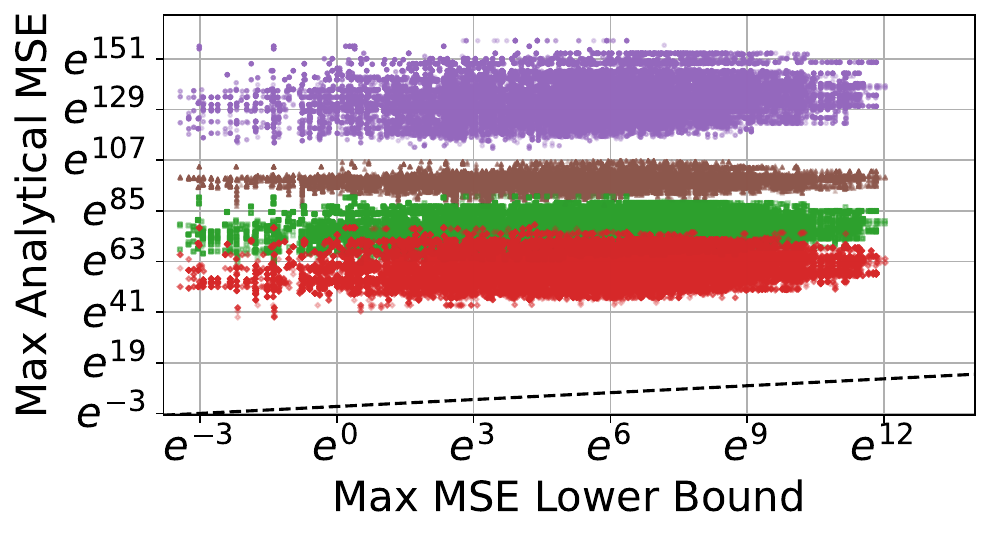}
                        \caption{L32H29 of Qwen3-4B}
                        \label{fig:main-b}
                    \end{subfigure}
                \end{minipage}%
                \hfill
                \begin{minipage}[t]{0.33\textwidth}
                    \centering

                    \begin{subfigure}[t]{\linewidth}
                        \centering
                        \includegraphics[width=\linewidth]{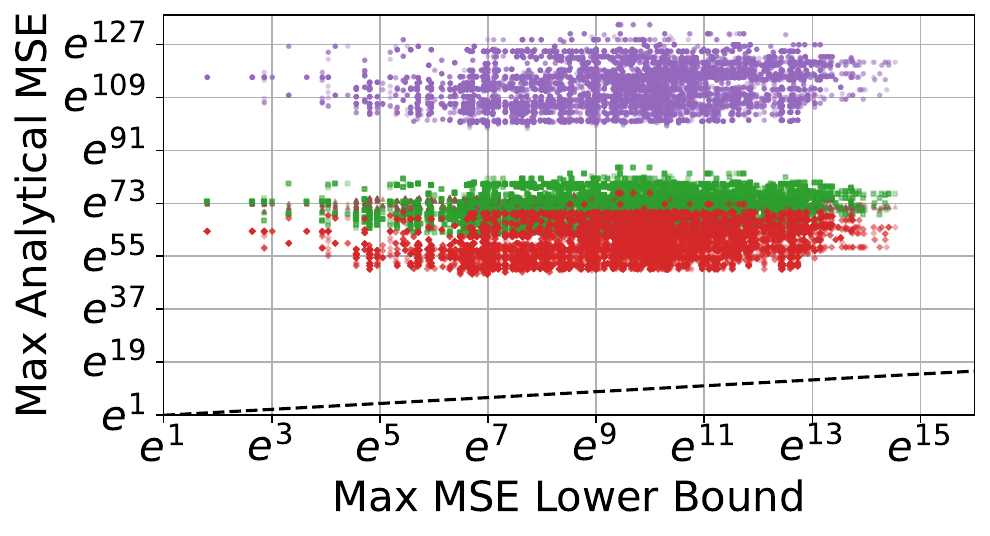}
                        \caption{L3H3 of Qwen3-8B}
                        \vspace{2ex}
                        \label{fig:main-c}
                    \end{subfigure}
                    
                    \begin{subfigure}[t]{\linewidth}
                        \centering
                        \includegraphics[width=\linewidth]{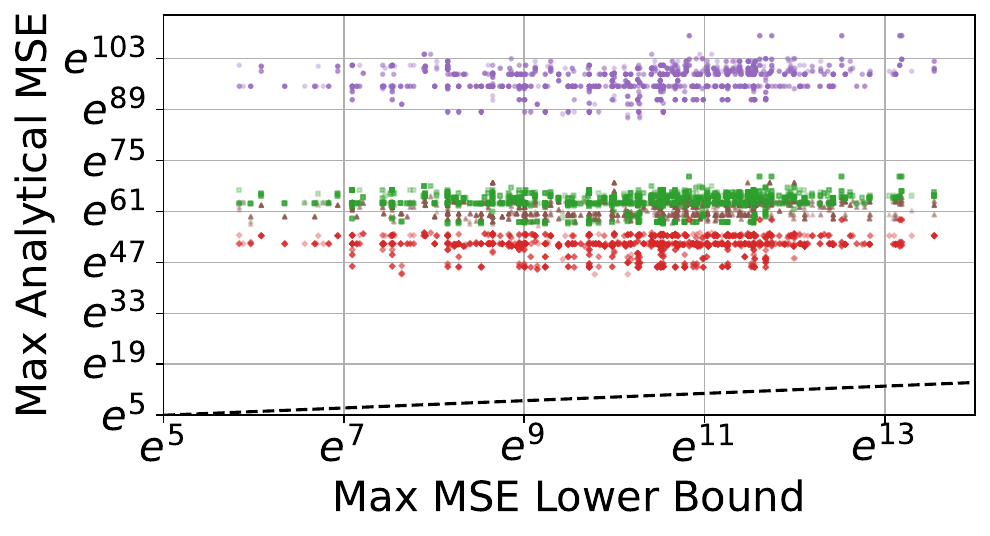}
                        \caption{L34H30 of Qwen3-8B}
                        \label{fig:main-d}
                    \end{subfigure}
                \end{minipage}%
                \hfill
                \begin{minipage}[t]{0.33\textwidth}
                    \centering

                    \begin{subfigure}[t]{\linewidth}
                        \centering
                        \includegraphics[width=\linewidth]{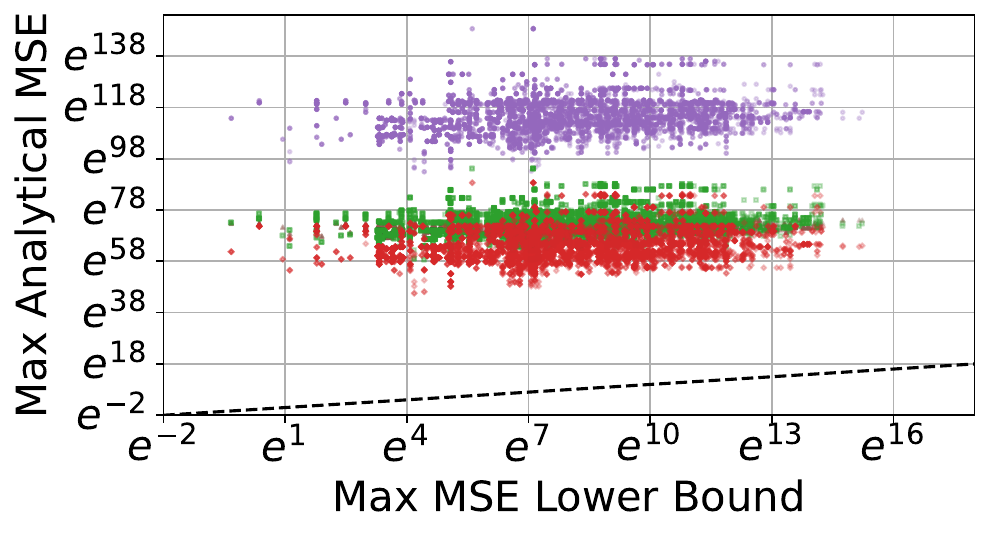}
                        \caption{L24H5 of Qwen3-14B}
                        \vspace{2ex}
                        \label{fig:main-e}
                    \end{subfigure}
                    
                    \begin{subfigure}[t]{\linewidth}
                        \centering
                        \includegraphics[width=\linewidth]{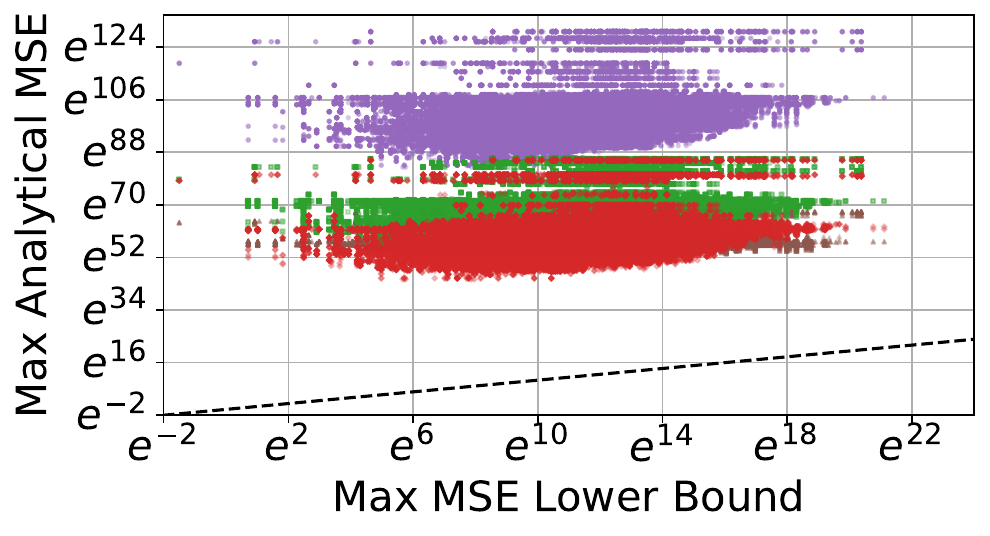}
                        \caption{L28H33 of Qwen3-14B}
                        \label{fig:main-f}
                    \end{subfigure}
                \end{minipage}

                \caption{
                    Comparison of the lower bound in \Cref{thm:attention-map-variance} with the maximum analytical MSE for $n=8$ query--key submatrices satisfying \Cref{ass:distinct-maximizing-columns}.
                    Every point is above the equality line, showing that each measured error is no smaller than the lower bound established by \Cref{thm:attention-map-variance}.
                }
                \label{fig:attention_map_verification}
            \end{figure*}

            \Cref{fig:attention_map_verification} compares the lower bound in \Cref{thm:attention-map-variance} with the maximum analytical MSE over each $n=8$ query--key submatrix selected from the attention maps of Qwen3 models.
            Within the evaluated attention maps, we exhaustively enumerate all selections of $n=8$ queries and $n=8$ keys such that all entries of the resulting submatrix are unmasked.
            The lower bound grows exponentially, and all plotted points remain far above the dashed line representing equality between the error and its lower bound.
            These results support the lower bound in \Cref{thm:attention-map-variance}, indicating a limitation of RF-based attention linearization in real-world LLMs.

\begin{figure}[t]
                \centering
                \includegraphics[width=0.85\columnwidth]{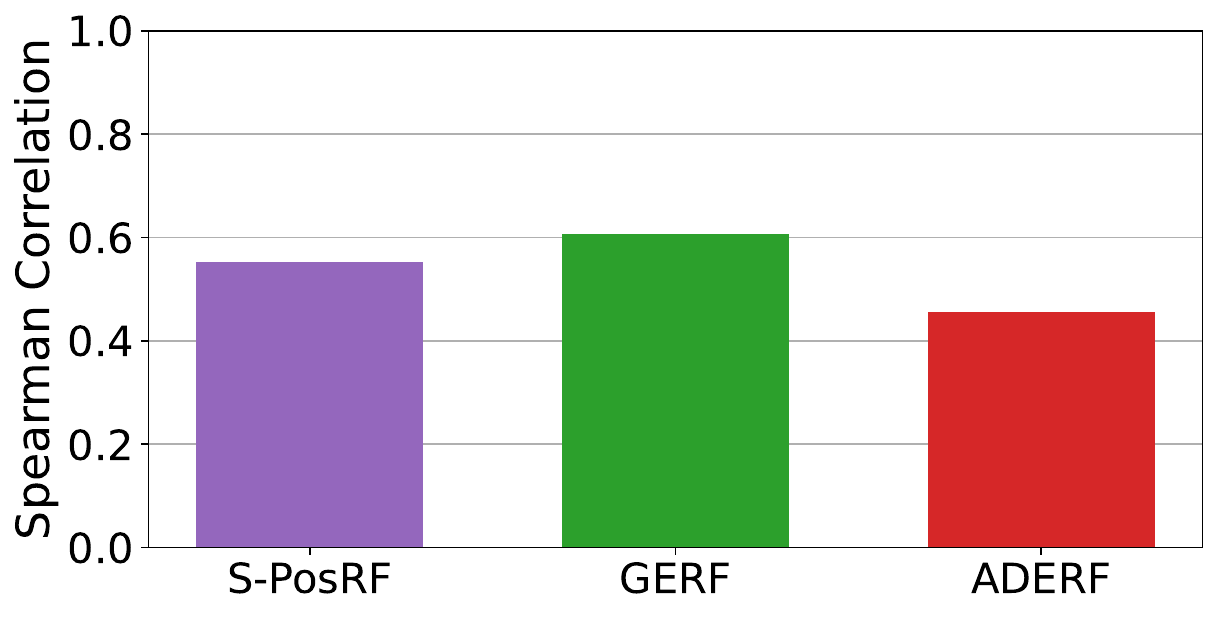}
                \caption{
                    Spearman correlations between row-wise exponential kernel MSE and normalized-attention MSE.
                    These errors are positively correlated for all RF constructions.
                }
                \label{fig:softmax_kernel_mse_correlation}
            \end{figure}

        \paragraph{Correlation Between Exponential-Kernel and Softmax-Attention Approximation.}
            We empirically measure the association between the RF approximation errors of the exponential kernel and softmax attention.
            For the 16th row of the attention map, we compute the MSEs of the exponential-kernel and softmax approximations.
            \Cref{fig:softmax_kernel_mse_correlation} reports the Spearman correlation between these two row-wise MSEs for three RF constructions
            \footnote{
                We exclude S-TrigRF because its signed kernel estimates do not guarantee a positive normalization denominator bounded away from zero, making stable evaluation of the normalized MSE difficult.
                } on Qwen3-8B.
            All three correlations are positive, ranging from $0.46$ to $0.61$.
            These results provide empirical evidence that attention rows with larger exponential-kernel approximation errors tend to have larger MSE after softmax normalization.

        \subsection{Training-Free Linearization on \mbox{Downstream Benchmarks}}\label{subsec:downstream_evaluation}
            \begin{figure*}[t]
                \centering

                \includegraphics[width=0.85\textwidth]{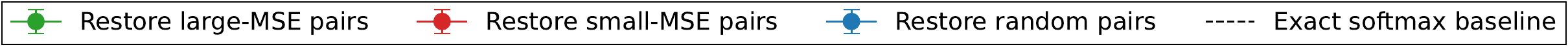}

                \vspace{0.25ex}

                \begin{subfigure}[t]{0.33\textwidth}
                    \centering
                    \includegraphics[width=\linewidth]{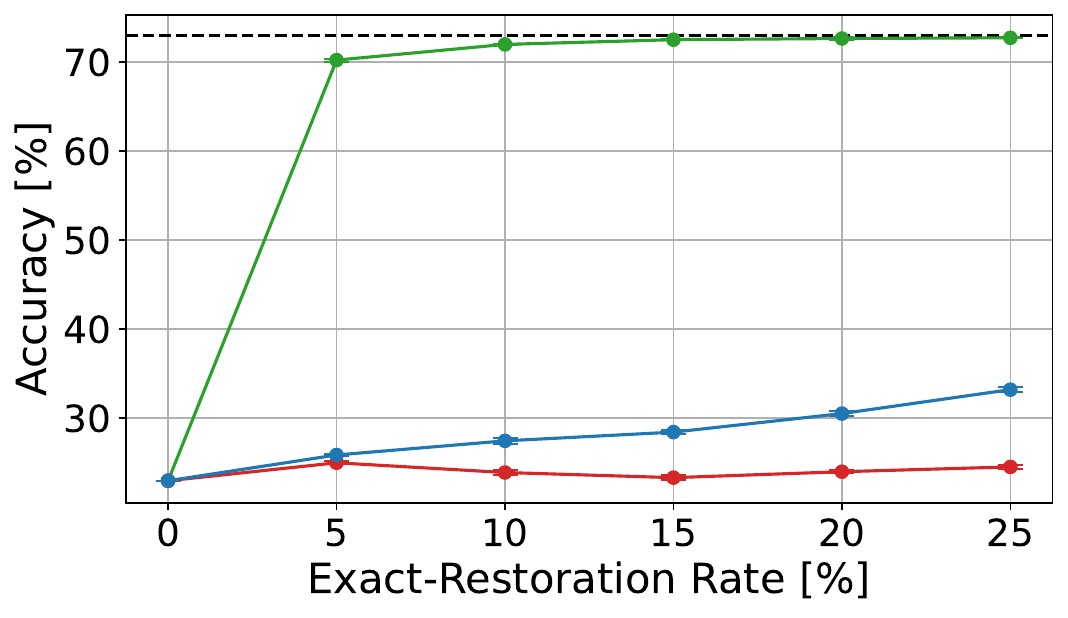}
                \end{subfigure}%
                \hfill
                \begin{subfigure}[t]{0.33\textwidth}
                    \centering
                    \includegraphics[width=\linewidth]{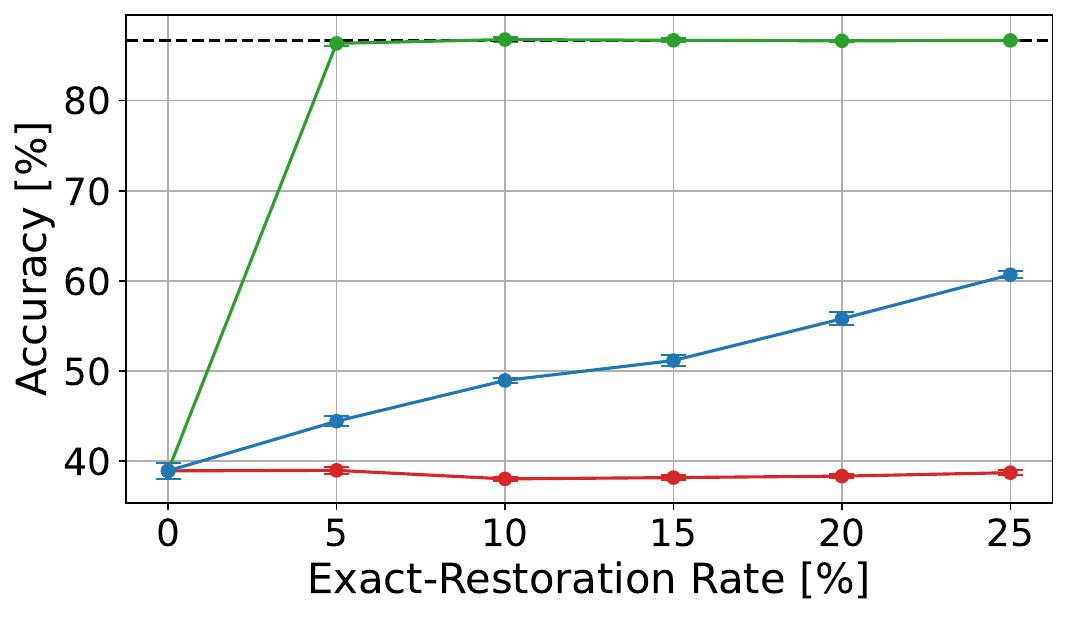}
                \end{subfigure}%
                \hfill
                \begin{subfigure}[t]{0.33\textwidth}
                    \centering
                    \includegraphics[width=\linewidth]{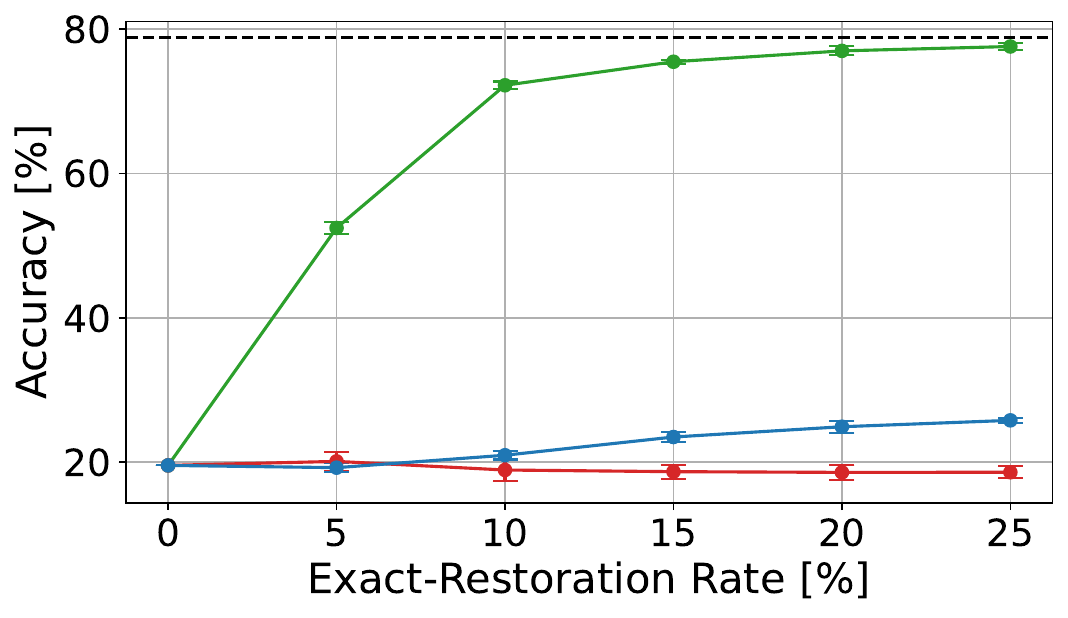}
                \end{subfigure}
                \hfill
                \begin{subfigure}[t]{0.33\textwidth}
                    \centering
                    \includegraphics[width=\linewidth]{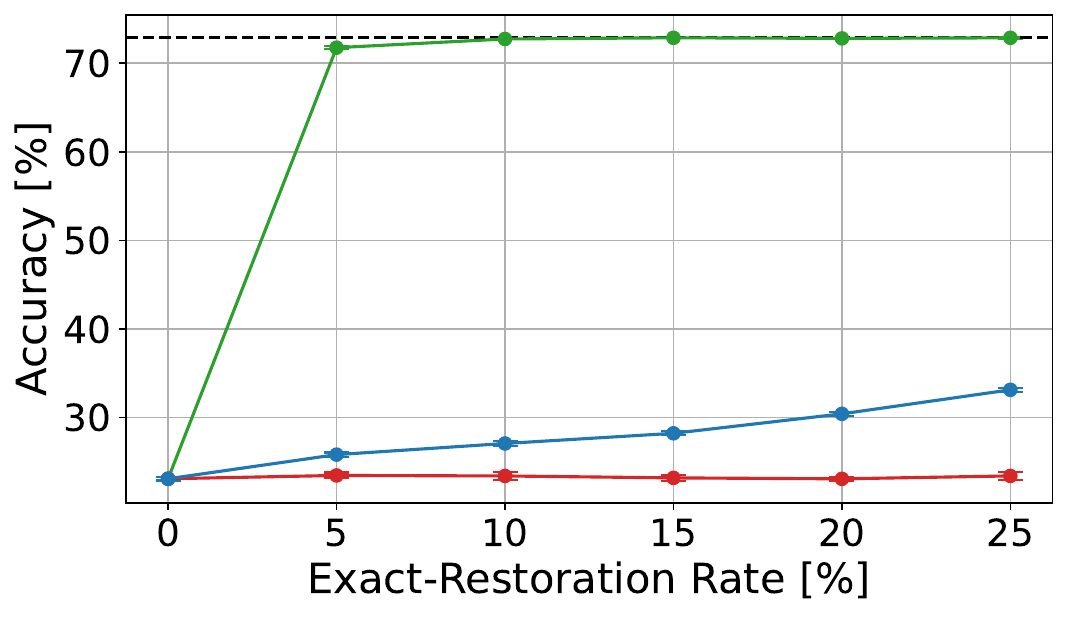}
                    \caption{MMLU}
                \end{subfigure}
                \hfill
                \begin{subfigure}[t]{0.33\textwidth}
                    \centering
                    \includegraphics[width=\linewidth]{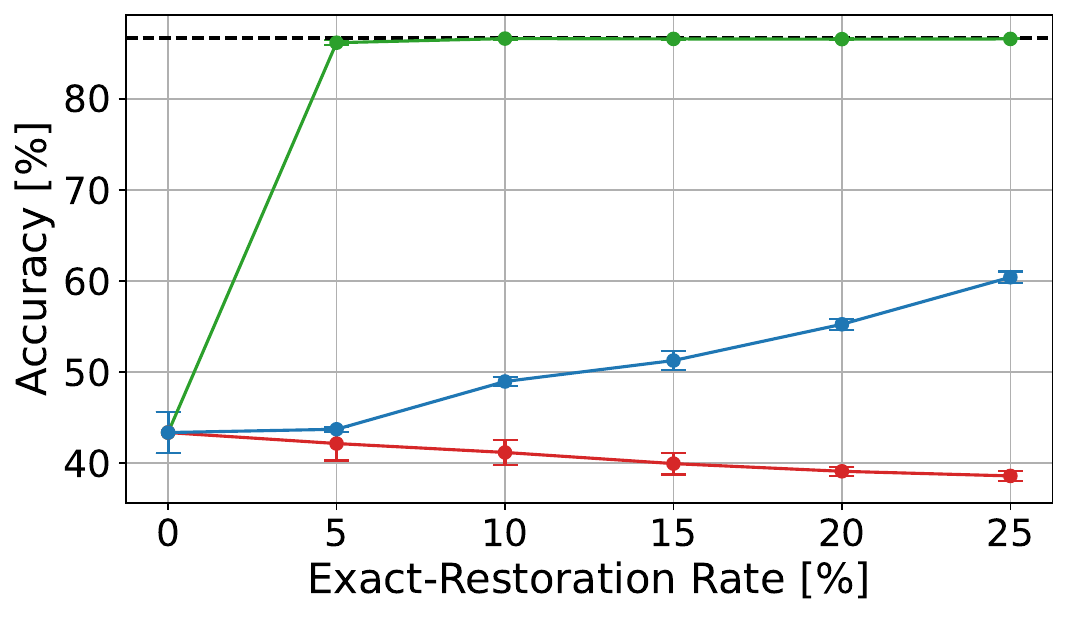}
                    \caption{BoolQ}
                \end{subfigure}
                \hfill
                \begin{subfigure}[t]{0.33\textwidth}
                    \centering
                    \includegraphics[width=\linewidth]{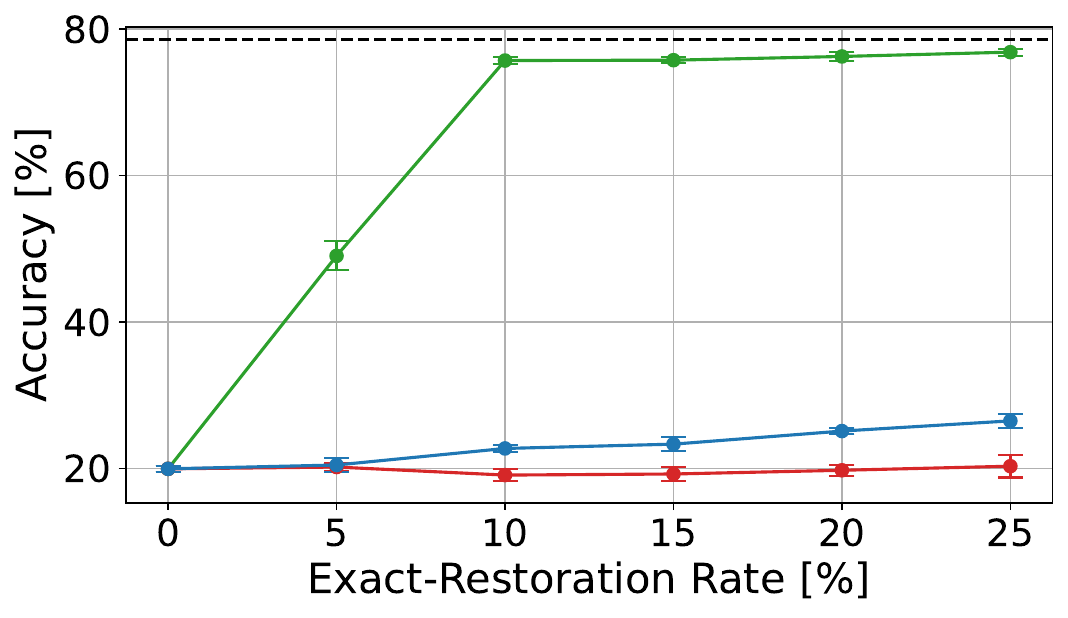}
                    \caption{CommonsenseQA}
                \end{subfigure}
                \caption{
                    Zero-shot accuracy of Qwen3-8B after training-free hybrid decoding with S-PosRF (top) and ADERF (bottom).
                    Restoring just a small number of pairs with large analytical MSE recovers accuracy.
                    Similar results are obtained for Qwen3-4B (see \AppCref{app:additional_exps}).
                }
                \label{fig:downstream_conversion}
            \end{figure*}

            Finally, we evaluate whether RF estimates with large analytical MSE contribute to downstream accuracy degradation in training-free linearization.
            For Qwen3-8B, we employ the training-free hybrid decoding~\citep{exact_conversion} and two RF constructions to approximate the exponential-kernel values between the final query and the prefix keys.
            For each head, we rank the corresponding query--prefix-key pairs by their analytical MSE under each RF construction.
            We define the \textit{exact-restoration rate} as the fraction of query--prefix-key pairs restored to exact exponential-kernel computation.
            For each rate, we restore the largest-MSE pairs, the smallest-MSE pairs, or randomly selected pairs.
            \Cref{fig:downstream_conversion} shows zero-shot accuracy at different exact-restoration rates.
            Under the original setting of \citet{exact_conversion} (corresponding to an exact-restoration rate of $0\%$), accuracy falls substantially below the exact softmax baseline on all benchmarks.
            Restoring large-MSE pairs rapidly brings accuracy close to the baseline on every benchmark, and for some benchmarks, even a very slight restoration is sufficient.
            In contrast, accuracy remains largely unchanged when small-MSE pairs are restored and is generally even smaller than with random restoration.
            These contrasting results imply that approximating large-MSE pairs is a primary source of the accuracy degradation caused by training-free linearization.

%% file: 5_related_works.tex
\section{Related Work}

\paragraph{Attention Linearization.}
    Linear attention provides an efficient alternative to softmax attention.
    Early approaches replaced the exponential kernel with other query--key separable functions and trained the linearized models from scratch~\citep{linear_attention,efficient_attention,cosformer}.
    As model scale increased, later work sought to obtain linear-attention models without training them from scratch.
    Most existing methods linearize softmax attention in a pretrained model and adapt the model through finetuning~\citep{finetuning_transformers_into_rnns,rfa,hedgehog,darkformer}.
    More recently, linearization without parameter updates has been explored.
    \citet{exact_conversion} establishes a training-free linearization to pretrained softmax-attention models using RFs.
    They introduce hybrid decoding (see \Cref{subsec:hybrid_decoding} for details) and show through several short examples that, even when the prefix is linearized without additional training, the model can still generate outputs that reflect information contained in the prefix.
    Our experiments show that a hybrid decoding variant retaining exact kernel computation for high-MSE pairs achieves near-baseline accuracy, suggesting a promising direction toward practical training-free linearization.

\paragraph{RF Constructions for the Exponential Kernel.}
    Several studies have investigated unbiased RF constructions that approximate the exponential kernel with lower variance (\ie, smaller MSE).
    A classical construction is trigonometric RF (TrigRF), which uses trigonometric feature functions~\citep{rff,rfa}.
    For softmax attention linearization, \citet{performer} introduced Positive RF (PosRF), whose kernel estimates are nonnegative.
    Later studies proposed RF constructions with lower exponential-kernel approximation error.
    \citet{hybrid_random_features} introduced a construction robust to the angle between queries and keys.
    \citet{chefs_random_table,DERF} adapted their RF constructions to input distributions by optimizing additional parameters while preserving unbiasedness for the exponential kernel.
    Our work establishes that large worst-case approximation errors are unavoidable for all of these RF constructions.

\paragraph{Theoretical Analyses of RF Construction.}
    Theoretical work has also addressed the design and analysis of RF constructions for the exponential kernel.
    \citet{luo_kernelized_attention} provided a high-probability guarantee for PosRF approximation of softmax attention, with a feature-dimension bound that grows exponentially with the input norm.
    For RF representations that use the same feature function on both inputs (\ie, $\bm{f}=\bm{g}$), \citet{rf_equivalent} gave an importance-sampling distribution that minimizes average variance over the input distributions and an upper bound on the minimum average variance.
    Our work contributes to this line of research by establishing the optimal order of the minimax worst-case MSE over bounded inputs for unbiased RF constructions of the exponential kernel.

%% file: a_2_limitations.tex
\section{Limitations}
    Our results have the following limitations:
    1) We theoretically analyzed the approximation error of unbiased RF estimators for the exponential kernel, whereas we evaluated the softmax approximation error only empirically. 
    Extending our minimax worst-case MSE analysis to softmax attention remains future work. 
    Existing studies have provided theoretical analyses of RF-based softmax approximation using self-normalized importance sampling and control variates~\citep{self_importance_sampling,control_variates}, and these perspectives may provide useful starting points for such an extension.
    2) Our theoretical analysis showed that RF-based attention linearization can incur large approximation error, and our empirical results demonstrated that this error can lead to the failure of RF-based training-free linearization. 
    However, our results do not prove that large approximation error necessarily causes training-free linearization to fail.

%% file: 6_conclusion.tex
\section{Conclusion}
    This paper established two theoretical limitations of training-free RF-based linearization by analyzing unbiased RF approximation of the exponential kernel.
    First, the optimal worst-case MSE over norm-bounded inputs grows exponentially with the square of the input norm bound.
    Second, the maximum kernel-approximation MSE admits an exponential lower bound under certain input configurations observed in pretrained LLMs.
    These results show that exponentially large kernel-approximation MSE is unavoidable in both general and practical settings, regardless of the unbiased RF construction.
    Experiments on synthetic inputs and pretrained LLMs supported these theoretical results.
    Furthermore, in training-free hybrid decoding experiments, we found that restoring exact kernel computation for a small fraction of query--key pairs with the largest analytical MSE brings accuracy close to the original softmax baseline.
    This finding suggests that high-MSE kernel approximations can substantially contribute to downstream accuracy degradation, motivating the exploration of selective exact computation for such pairs as a route toward training-free linearization with practical downstream performance.

%% file: 7_acknowledgments.tex
\section*{Acknowledgments}
This work was supported in part by JSPS KAKENHI Grant Number JP23H05489, JP25K03092, JP25KJ1236, and JST-ALCA-Next Japan Grant \# JPMJAN24F3.

%% file: 8_statements.tex
\section*{Statements}

\paragraph{AI Use Statement.}
In this work, we used generative AI tools for research ideation and execution, including exploring mathematical formulations, deriving theoretical results, and developing mathematical proofs.
We identified the research questions, directed the theoretical investigations, and provided supporting mathematical insights, while generative AI tools primarily derived the main theoretical results and their proofs.
We designed the experiments, including the synthetic dataset, and used generative AI tools to implement the experimental code.
We have not used generative AI tools to directly generate synthetic datasets or to draft sections of the paper.
Additionally, we used generative AI tools to aid or polish writing and for retrieval and discovery (e.g., finding related work).
We have reviewed all AI-assisted work, including source materials, mathematical proofs, and code, and verified the correctness of the proofs.
We take responsibility for the final content of this paper, including text, claims, and artifacts produced with AI assistance.

\paragraph{Ethics Statement.}
This work presents a theoretical analysis of approximations to softmax attention and evaluations using synthetic data and existing benchmarks.
All models and datasets were used in accordance with their respective terms of use.

\paragraph{Reproducibility Statement.}
We state the assumptions in our theoretical results in the main manuscript and appendix.
Complete proofs are provided in \AppCref{sec:proofs_app}.
Our code is available at \url{https://github.com/Hikari43/RF-for-TFL}.

%% file: a_0_proofs_1_column.tex
\section{Proofs of Main Theorems}\label{sec:proofs_app}
    This section provides the detailed proofs of the theoretical results in the main manuscript.
    In this section, all expectations and variances are taken with respect to $\omega\sim p$ unless otherwise specified.

    \begin{lemma}\label{lem:variance-lower-bound_app}
        For query vectors ${\bm{q}_1,\dots,\bm{q}_n\in\mathbb{R}^d}$ and key vectors ${\bm{k}_1,\dots,\bm{k}_n\in\mathbb{R}^d}$, let 
        \begin{equation*}
        \bm{K}=(k_{ij})_{i,j=1}^{n}\in\mathbb{R}^{n\times n}
        \end{equation*}
        be the corresponding kernel matrix defined as ${k_{ij}:=\exp\!\left(\bm{q}_i^{\top}\bm{k}_j\right)}$.
        Consider $D$-dimensional feature maps $\bm{f}(\,\cdot\,;\omega),~\bm{g}(\,\cdot\,;\omega)\colon\mathbb{R}^d\to\mathbb{R}^D$, where $\omega\sim p$.
        Define ${z_{ij}(\omega) := \bm{f}(\bm{q}_i;\omega)^{\top} \bm{g}(\bm{k}_j;\omega)}$, and suppose that it is unbiased for every pair:
        \begin{equation*}
            \mathbb{E}\!\left[z_{ij}(\omega)\right]=k_{ij}, \qquad 1\le i,j\le n.
        \end{equation*}
        Given independent samples $\omega_1,\dots,\omega_m\sim p$, define the MC estimator
        \begin{equation*}
            \hat{k}_m(\bm{q}_i,\bm{k}_j) := \frac{1}{m}\sum_{r=1}^{m}z_{ij}(\omega_r).
        \end{equation*}
        Then, for any choice of $\bm{f}$, $\bm{g}$, and $p$ for which all $z_{ij}(\omega)$ have finite second moments, we have
        \begin{equation*}
            \max_{1\le i,j\le n} 
            \mse
                \left(
                    \hat{k}_m\left(\bm{q}_i, \bm{k}_j \right)
                \right)
            \ge
            \frac{1}{mn^2} \left( \frac{\|\bm{K}\|_*^2}{D} - \|\bm{K}\|_F^2 \right).
        \end{equation*}
    
        \begin{proof}
            For each $\omega$, we first define
            \begin{equation*}
                \begin{gathered}
                    \bm{Z}(\omega)
                    :=
                    \bm{F}(\omega)\bm{G}(\omega)^{\top}
                    \in \mathbb{R}^{n\times n}, \\
                    \bm{F}(\omega)
                    :=
                    \begin{bmatrix}
                        \bm{f}(\bm{q}_1;\omega)^{\top} \\
                        \vdots \\
                        \bm{f}(\bm{q}_n;\omega)^{\top}
                    \end{bmatrix}
                    \in \mathbb{R}^{n\times D}, \qquad
                    \bm{G}(\omega)
                    :=
                    \begin{bmatrix}
                        \bm{g}(\bm{k}_1;\omega)^{\top} \\
                        \vdots \\
                        \bm{g}(\bm{k}_n;\omega)^{\top}
                    \end{bmatrix}
                    \in \mathbb{R}^{n\times D},
                \end{gathered}
            \end{equation*}
            where the $(i, j)$-entry of $\bm{Z}(\omega)$ is $z_{ij}(\omega)$; thus, the unbiasedness assumption gives $\mathbb{E}\!\left[ \bm{Z}(\omega) \right] = \bm{K}$.
            Since $\mathbb{E}[z_{ij}(\omega)] = k_{ij}$, the sum of the MSEs of all entries is
            \begin{equation*}
                \begin{aligned}
                    \sum_{i,j=1}^{n} 
                    \mse
                    \left(
                        \hat{k}_m\left(\bm{q}_i, \bm{k}_j \right)
                    \right)
                    &=
                    \frac{1}{m}\sum_{i,j=1}^{n} \mathbb{V} \!\left[ z_{ij}(\omega) \right]\\
                    &=
                    \frac{1}{m}\sum_{i,j=1}^{n} \mathbb{E}\!\left[ \left( z_{ij}(\omega)-k_{ij} \right)^2 \right]
                    \\
                    &=
                    \frac{1}{m}\mathbb{E}\! \left[ \sum_{i,j=1}^{n} \left( z_{ij}(\omega)-k_{ij} \right)^2 \right]
                    \\
                    &=
                    \frac{1}{m}\mathbb{E}\! \left[ \|\bm{Z}(\omega)-\bm{K}\|_F^2 \right].
                \end{aligned}
            \end{equation*}
            By expanding the squared Frobenius norm $\|\bm{Z}(\omega)-\bm{K}\|_F^2$ and using the unbiasedness assumption, the equivalent expression for the sum of MSEs is
            \begin{align}
                \sum_{i,j=1}^{n} 
                \mse
                \left(
                    \hat{k}_m\left(\bm{q}_i, \bm{k}_j \right)
                \right)
                &=
                \frac{1}{m}\mathbb{E}\!\left[ \|\bm{Z}(\omega)-\bm{K}\|_F^2 \right] \notag \\
                &=
                \frac{1}{m}\mathbb{E} \!\left[ \|\bm{Z}(\omega)\|_F^2 - 2\trace \!\left( \bm{Z}(\omega)^{\top}\bm{K} \right) + \|\bm{K}\|_F^2 \right] \notag \\
                &=
                \frac{1}{m}\left(\mathbb{E} \!\left[ \|\bm{Z}(\omega)\|_F^2 \right] - 2\trace \!\left( \mathbb{E} \left[ \bm{Z}(\omega) \right]^{\top} \bm{K} \right) + \|\bm{K}\|_F^2\right) \notag \\
                &=
                \frac{1}{m}\left(\mathbb{E} \!\left[ \|\bm{Z}(\omega)\|_F^2 \right] - 2\trace \!\left( \bm{K}^{\top}\bm{K} \right) + \|\bm{K}\|_F^2\right) \notag \\
                &=
                \frac{1}{m}\left(\mathbb{E} \!\left[ \|\bm{Z}(\omega)\|_F^2 \right] - \|\bm{K}\|_F^2\right). \label{eq:sum_of_variance_eq}
            \end{align}
            We now only need to find the lower bound of the first term $\mathbb{E} \!\left[ \|\bm{Z}(\omega)\|_F^2 \right]$ in \Cref{eq:sum_of_variance_eq}.
            Since $\bm{Z}(\omega)=\bm{F}(\omega)\bm{G}(\omega)^{\top}$, we have ${\rank(\bm{Z}(\omega))\le D}$.
            Therefore, by using the standard rank--norm inequality $\|\bm{X}\|_* \le \sqrt{r}\|\bm{X}\|_F$ for matrices of rank at most $r$, we have
            \begin{equation}
                \|\bm{Z}(\omega)\|_F
                \ge
                \frac{1}{\sqrt{D}}\|\bm{Z}(\omega)\|_*. \label{eq:frobenius_nuclear}
            \end{equation}
            Combining \Cref{eq:frobenius_nuclear} with Jensen's inequality, we obtain
            \begin{align}
                \mathbb{E}\!\left[
                    \|\bm{Z}(\omega)\|_F^2
                \right]
                &\ge
                \left(
                    \mathbb{E}\!\left[
                        \|\bm{Z}(\omega)\|_F
                    \right]
                \right)^2
                \tag*{\text{(since \(x\mapsto x^2\) is convex)}} \\
                &\ge
                \frac{1}{D}
                \left(
                    \mathbb{E}\!\left[
                        \|\bm{Z}(\omega)\|_*
                    \right]
                \right)^2 \notag\\
                &\ge
                \frac{1}{D}
                \left\|
                    \mathbb{E}[\bm{Z}(\omega)]
                \right\|_*^2
                \tag*{\text{(since $\|\cdot\|_*$ is convex)}} \\
                &=
                \frac{1}{D}\|\bm{K}\|_*^2.\label{eq:expect_frobenius_nuclear}
            \end{align}
            By substituting \Cref{eq:expect_frobenius_nuclear} into \Cref{eq:sum_of_variance_eq}, we have
            \begin{equation}
                \sum_{i,j=1}^{n}
                \mse
                \left(
                    \hat{k}_m\left(\bm{q}_i, \bm{k}_j \right)
                \right)
                \ge
                \frac{1}{m}\left(\frac{1}{D}\|\bm{K}\|_*^2 - \|\bm{K}\|_F^2\right). \label{eq:sum_var_lower_bound}
            \end{equation}
            \Cref{eq:sum_var_lower_bound} gives the desired lower bound since the maximum of $n^2$ MSE terms is at least their average:
            \begin{align*}
                \max_{1\le i,j\le n}
                \mse
                \left(
                    \hat{k}_m\left(\bm{q}_i, \bm{k}_j \right)
                \right)
                &\ge
                \frac{1}{n^2}
                \sum_{i,j=1}^{n}
                \mse
                \left(
                    \hat{k}_m\left(\bm{q}_i, \bm{k}_j \right)
                \right) \\
                &\ge
                \frac{1}{mn^2}
                \left(
                    \frac{\|\bm{K}\|_*^2}{D}
                    -
                    \|\bm{K}\|_F^2
                \right).
            \end{align*}
            Note that the bound is informative (\ie, non-negative) only when $\|\bm{K}\|_*^2/\|\bm{K}\|_F^2\ge D$, which requires $n \ge D$.
        \end{proof}
    \end{lemma}
    \Cref{lem:variance-lower-bound_app} gives an approximation error lower bound for any finite collection of query--key pairs.
    We now apply \Cref{lem:variance-lower-bound_app} to inputs contained in a radius-$R$ ball, \ie, $\|\bm{q}\|, \|\bm{k}\|\le R$, and obtain a minimax lower bound on the worst-case RF approximation error for the entire bounded input domain:
\begin{theorem}\label{thm:minimax-variance_app}
    If ${d\ge D}$ and ${R^2\ge \frac{1}{2}\log(4D)}$, the minimax worst-case MSE satisfies
    \begin{equation*}
        \inf_{\bm{f},\,\bm{g},\,p}
        \sup_{\|\bm{q}\|,\|\bm{k}\|\le R}
        \mse
        \left(
            \hat{k}_m\left(\bm{q}, \bm{k} \right)
        \right)
        =
        \Theta\!\left(\frac{\exp\!\left({2R^2}\right)}{mD}\right).
    \end{equation*}
        \begin{proof}
            We prove the lower and upper bounds separately.
    
            \paragraph{Lower Bound.}
                Let $\bm{e}_1,\dots,\bm{e}_d\in\mathbb{R}^d$ be the standard basis
                vectors, and define
                \begin{equation*}
                    \bm{u}_i
                    :=
                    \begin{cases}
                        \bm{e}_i, & 1\le i\le d, \\
                        -\bm{e}_{i-d}, & d+1\le i\le 2d.
                    \end{cases}
                \end{equation*}
                Define the $2d$ queries and $2d$ keys by $\bm{q}_i=\bm{k}_i=R\bm{u}_i$ for $i=1,\dots,2d$.
                These vectors all satisfy $\|\bm{q}_i\|, \|\bm{k}_i\|\le R$.
                For these queries and keys, let $\bm{K}=(k_{ij})_{i,j=1}^{2d}\!\in\!\mathbb{R}^{2d\times 2d}$ be the
                corresponding kernel matrix. Its entries are given by
                \begin{align}
                    k_{ij}
                    &=
                    \exp\!\left(\bm{q}_i^{\top}\bm{k}_j\right)\notag\\
                    &=
                    \exp\!\left(R^2\bm{u}_i^{\top}\bm{u}_j\right).
                    \label{eq:thr2_kernel_mat}
                \end{align}
                We first evaluate the nuclear norm of $\bm{K}$.
                Since the matrix $\bm{K}$ defined by \Cref{eq:thr2_kernel_mat} is positive semidefinite, its singular values are equal to its eigenvalues; thus, the nuclear norm of $\bm{K}$ is given by $\|\bm{K}\|_*=\trace(\bm{K})$.
                Since $k_{ii}=e^{R^2}$, we obtain
                \begin{align}
                    \|\bm{K}\|_*^2
                    &=
                    \left(\trace(\bm{K})\right)^2\notag\\
                    &=
                    (2d)^2 \exp\!\left(2R^2\right).
                    \label{eq:minimax_nuclear_norm}
                \end{align}
            Next, we evaluate the squared Frobenius norm of $\bm{K}$.
            For $i\ne j$, the definition of $\bm{u}_i$ gives $\bm{u}_i^{\top}\bm{u}_j\le 0$; thus, we obtain $k_{ij}^2 \le 1$.
            Therefore, the following bound holds:
            \begin{equation}
                \|\bm{K}\|_F^2
                =
                \sum_{i=1}^{2d} k_{ii}^2 + \sum_{\substack{1\le i,j\le 2d\\ i\ne j}} k_{ij}^2
                \le
                2d\exp\!\left(2R^2\right) + 2d(2d-1). \label{eq:minimax_frobenius_norm}
            \end{equation}
        Applying \Cref{lem:variance-lower-bound_app} with $n=2d$ and using
        \Cref{eq:minimax_nuclear_norm,eq:minimax_frobenius_norm}, we obtain
        \begin{align}
            \max_{1\le i,j\le 2d}
            \mse
        \left(
            \hat{k}_m\left(\bm{q}_i, \bm{k}_j \right)
        \right)
            &\ge
            \frac{1}{m(2d)^2}
            \left(
                \frac{(2d)^2 \exp\!\left(2R^2\right)}{D} - 2d\exp\!\left(2R^2\right) - 2d(2d-1)
            \right) \notag \\ 
            &=
            \frac{1}{m}\left(\left( \frac{1}{D} - \frac{1}{2d} \right) \exp\left(2R^2\right) - 1 +\frac{1}{2d} \right)\notag \\
            &\ge
            \frac{1}{m}\left(\frac{1}{2D} \exp\left(2R^2\right) - 1\right) \tag{since $d \ge D$} \\
            &\ge
            \frac{1}{4mD} \exp\left(2R^2\right). \tag{since $R^2 \ge \frac{1}{2}\log\!\left(4D\right)$}
        \end{align}
        All selected queries and keys are in the radius-$R$ ball, and the above lower bound holds for every admissible choice of $\bm{f}$, $\bm{g}$, and $p$. Therefore, we obtain the lower bound of the minimax worst-case MSE:
        \begin{align}
            \inf_{\bm{f},\,\bm{g},\,p}\sup_{\|\bm{q}\|\le R,\,\|\bm{k}\|\le R}
            \mse
        \left(
            \hat{k}_m\left(\bm{q}, \bm{k} \right)
        \right)
            &\ge
            \inf_{\bm{f},\,\bm{g},\,p}\max_{1\le i,j\le 2d}
            \mse
        \left(
            \hat{k}_m\left(\bm{q}_i, \bm{k}_j \right)
        \right)
            \notag\\
            &\ge
            \frac{1}{4mD} \exp\left(2R^2\right). \label{eq:minimax_lower_bound}
        \end{align}

\paragraph{Upper Bound.}
    We now construct one choice of $\bm{f}$, $\bm{g}$, and $p$ whose worst-case MSE is $O\!\left(\frac{\exp\!(2R^2)\!}{mD}\right)$.
    We prove the upper bound by a standard random Fourier feature (RFF) construction~\citep{rff}.
    Let ${\bm{\xi}_1,\dots,\bm{\xi}_D\overset{\mathrm{i.i.d.}}{\sim} \mathcal{N}(\bm{0},\bm{I}_d)}$ and ${b_1,\dots,b_D\overset{\mathrm{i.i.d.}}{\sim}U[0,2\pi]}$. 
    For $l=1, ..., D$, define the $l$-th entry of $\bm{f}$ and $\bm{g}$ as 
    \begin{align*}
        f_l(\bm{q};\omega)
        &:=
        \sqrt{\frac{2}{D}}\,
        \exp\!\left(\frac{\|\bm{q}\|^2}{2}\right)
        \cos\!\left(\bm{\xi}_l^{\top}\bm{q}+b_l\right), \\
        g_l(\bm{k};\omega)
        &:=
        \sqrt{\frac{2}{D}}\,
        \exp\!\left(\frac{\|\bm{k}\|^2}{2}\right)
        \cos\!\left(\bm{\xi}_l^{\top}\bm{k}+b_l\right).
    \end{align*}
    This construction gives an unbiased estimator of the exponential kernel:
    \begin{align*}
        \mathbb{E}_{\omega\sim p}
        \!\left[
            \bm{f}(\bm{q};\omega)^{\top}
            \bm{g}(\bm{k};\omega)
        \right]
        &=
        \exp\!\left(
            \frac{\|\bm{q}\|^2+\|\bm{k}\|^2}{2}
        \right)
        \exp\!\left(
            -\frac{\|\bm{q}-\bm{k}\|^2}{2}
        \right) \\
        &=
        \exp\!\left(\bm{q}^{\top}\bm{k}\right).
    \end{align*}
    For $\|\bm{q}\|, \|\bm{k}\| \le R$, view the estimator as follows:
    \begin{equation*} 
        \bm{f}(\bm{q};\omega)^{\top}\bm{g}(\bm{k};\omega) = \frac{1}{D}\sum_{l=1}^{D} x_l,
        \qquad x_l := 2 \exp\!\left( \frac{\|\bm{q}\|^2+\|\bm{k}\|^2}{2} \right) \cos\!\left(\bm{\xi}_l^{\top}\bm{q}+b_l\right) \cos\!\left(\bm{\xi}_l^{\top}\bm{k}+b_l\right).
    \end{equation*} 
    The random variables $x_1,\dots,x_D$ are independent because $(\bm{\xi}_l,b_l)$ are independent across $l$. 
    Furthermore, since the cosine terms are bounded in absolute value by $1$, we have 
    \begin{equation*} 
        |x_l| \le 2 \exp\!\left( \frac{\|\bm{q}\|^2+\|\bm{k}\|^2}{2} \right) \le 2\exp(R^2). 
    \end{equation*} 
    Therefore, the following inequality holds:
    \begin{align*} 
        \mathbb{V}_{\omega\sim p} \!\left[ \bm{f}(\bm{q};\omega)^{\top} \bm{g}(\bm{k};\omega) \right]
        &= \mathbb{V} \!\left[ \frac{1}{D}\sum_{l=1}^{D}x_l \right] \\
        &= \frac{1}{D^2}\sum_{l=1}^{D}\mathbb{V}[x_l] \\
        &\le \frac{1}{D^2}\sum_{l=1}^{D} \mathbb{E}[x_l^2] \\
        &\le \frac{4}{D}\exp\!\left(2R^2\right).
    \end{align*}
    Finally, taking the supremum over $\|\bm{q}\|, \|\bm{k}\|\le R$ and using this choice of $\bm{f}$, $\bm{g}$, and $p$ in the infimum, we obtain the upper bound of the minimax worst-case MSE:
    \begin{equation}
        \inf_{\bm{f},\,\bm{g},\,p}
        \sup_{\|\bm{q}\|\le R,\,\|\bm{k}\|\le R}
        \mse
        \left(
            \hat{k}_m\left(\bm{q}, \bm{k} \right)
        \right)
        \le
        \frac{4}{mD}\exp\!\left(2R^2\right).\label{eq:minimax_upper_bound}
    \end{equation}
    Combining the lower bound in \Cref{eq:minimax_lower_bound} and the upper bound in \Cref{eq:minimax_upper_bound}, we obtain the order $\Theta\left(\frac{\exp(2R^2)}{mD}\right)$ for the minimax worst-case MSE.
    \end{proof}
\end{theorem}
In other words, for fixed $D$, keeping the worst-case MSE small requires $m$ to grow exponentially in $R^2$.
The corresponding minimax analysis for biased RF estimators remains future work.

We next refine the general lower bound in \Cref{lem:variance-lower-bound_app} by incorporating a structural assumption on the attention map, obtaining a more practical lower bound.

    \begin{theorem}\label{thm:attention-map-variance_app}
        Let $n\ge2$ and define $s_{ij} := \bm{q}_i^{\top}\bm{k}_j$.
        Suppose that the maximum entry of each row is attained at a distinct column. 
        More precisely, suppose that there exists a map ${\pi\colon \{1,\dots,n\}\to\{1,\dots,n\}}$ such that $s_{i,\pi(i)} = \max_{1\le j\le n} s_{ij}$ for $i\in\{1,\dots,n\}$, and $\pi(i)\ne \pi(j)$ for all $i\ne j$.
        Define the minimum row-wise maximum score and the minimum score margin by
            \begin{equation*}
                C
                :=
                \min_{1\le i\le n}s_{i,\pi(i)},
                \qquad
                \delta
                :=
                \min_{\substack{1\le i\le n\\j\ne\pi(i)}}
                \left(s_{i,\pi(i)}-s_{ij}\right).
            \end{equation*}
        Then, we obtain
        \begin{equation}
            \inf_{\bm{f},\,\bm{g},\,p} 
            \max_{1\le i,j\le n}
            \mse
        \left(
            \hat{k}_m\left(\bm{q}_i, \bm{k}_j \right)
        \right)
            \ge
            \frac{\exp(2C)}{m}
            \left(
                \frac{1}{D}
                -
                \frac{1+(n-1)e^{-2\delta}}{n}
            \right).
            \label{eq:slash_line_variance_lower_bound}
        \end{equation}

        \begin{proof}
        Let $a_i := k_{i,\pi(i)} = \exp(s_{i,\pi(i)})$, and define the diagonal matrix $\bm{A} := \operatorname{diag}(a_1,\dots,a_n)$.
        Since $s_{i,\pi(i)}\ge C$, we have $a_i \ge e^C$.
        We normalize each row by its maximum entry.
        Define
        \begin{equation*}
            \widetilde{\bm{K}}
            :=
            \bm{A}^{-1}\bm{K},
            \qquad
            \widetilde{\bm{Z}}(\omega)
            :=
            \bm{A}^{-1}\bm{Z}(\omega).
        \end{equation*}
        Let $\widetilde{z}_{ij}(\omega)$ be the $(i,j)$-entry of $\widetilde{\bm{Z}}(\omega)$.
        Since $\mathbb{E}[\bm{Z}(\omega)] = \bm{K}$, we have $\mathbb{E}\!\left[ \widetilde{\bm{Z}}(\omega) \right] = \widetilde{\bm{K}}$.
        Furthermore, since left multiplication by $\bm{A}^{-1}$ does not increase rank beyond the original rank, we have
        \begin{equation*}
            \rank\!\left(
                \widetilde{\bm{Z}}(\omega)
            \right)
            \le
            \rank\!\left(
                \bm{Z}(\omega)
            \right)
            \le
            D.
        \end{equation*}
        The proof of \Cref{lem:variance-lower-bound_app} only requires unbiasedness, finite second moments, and a rank bound of $D$.
        These properties also hold for $\widetilde{\bm{Z}}(\omega)$ as an estimator of $\widetilde{\bm{K}}$, so the same argument with $m=1$ yields
        \begin{equation}
            \max_{1\le i,j\le n}
            \mathbb{V}\!\left[
                \widetilde{z}_{ij}(\omega)
            \right]
            \ge
            \frac{1}{n^2}
            \left(
                \frac{\|\widetilde{\bm{K}}\|_*^2}{D}
                -
                \|\widetilde{\bm{K}}\|_F^2
            \right).
            \label{eq:normalized_rank_d_lower_bound}
        \end{equation}
        We next obtain the lower bound on $\|\widetilde{\bm{K}}\|^2_*$ and the upper bound on $\|\widetilde{\bm{K}}\|_F^2$.
        Let $\widetilde{k}_{ij}$ be the $(i, j)$-entry of $\widetilde{K}$.
        It satisfies 
        \begin{align}
            \widetilde{k}_{i,\pi(i)}
            &=
            \frac{k_{i,\pi(i)}}{a_i}\notag\\
            &=
            1.
            \label{eq:normalized_slash_line_one}
        \end{align}
        Also, for every $j\ne \pi(i)$,
        \begin{align*}
            k_{ij}
            &=
            \exp(s_{ij})\\
            &\le
            \exp(s_{i,\pi(i)}-\delta)\\
            &=
            e^{-\delta}a_i.
        \end{align*}
        Therefore, we have
        \begin{equation}
            \widetilde{k}_{ij}
            =
            \frac{k_{ij}}{a_i}
            \le
            e^{-\delta}
            \qquad
            (j\ne \pi(i)).
            \label{eq:normalized_off_slash_bound}
        \end{equation}
        Let $\bm{P}\in\mathbb{R}^{n\times n}$ be the permutation matrix corresponding to $\pi$:
        \begin{equation*}
            P_{i,\pi(i)}=1,
            \qquad
            P_{ij}=0
            \quad
            (j\ne \pi(i)).
        \end{equation*}
         Since the permutation matrix satisfies $\|\bm{P}\|=1$, we have
        \begin{align}
            \|\widetilde{\bm{K}}\|_*^2 
            &=
            \left(\max_{\|\bm{X}\|\le 1} \trace(\widetilde{\bm{K}}^\top \bm{X})\right)^2 \notag \\
            &\ge
            \left(\trace(\widetilde{\bm{K}}^\top \bm{P})\right)^2 \notag \\
            &=
            \left(\sum_{i=1}^{n}\widetilde{k}_{i,\pi(i)}\right)^2 \notag \\
            &\ge
            n^2.
            \label{eq:normalized_nuclear_lower}
        \end{align}
        On the other hand, using \Cref{eq:normalized_slash_line_one} and \Cref{eq:normalized_off_slash_bound}, each row of $\widetilde{\bm{K}}$ satisfies
        \begin{align*}
            \sum_{j=1}^{n}\widetilde{k}_{ij}^{\,2}
            &=
            \widetilde{k}_{i,\pi(i)}^{\,2}
            +
            \sum_{j\ne \pi(i)}
            \widetilde{k}_{ij}^{\,2}
            \\
            &\le
            1
            +
            (n-1)e^{-2\delta}.
        \end{align*}
        Summing over $i=1,\dots,n$, we obtain
        \begin{equation}
            \|\widetilde{\bm{K}}\|_F^2
            \le
            n\left(1+(n-1)e^{-2\delta}\right).
            \label{eq:normalized_frobenius_upper}
        \end{equation}
        Substituting \Cref{eq:normalized_nuclear_lower} and \Cref{eq:normalized_frobenius_upper} into \Cref{eq:normalized_rank_d_lower_bound}, we get
        \begin{align}
            \max_{1\le i,j\le n}
            \mathbb{V}
            \!\left[
                \widetilde{z}_{ij}(\omega)
            \right]
            &\ge
            \frac{1}{n^2}
            \left(
                \frac{n^2}{D}
                -
                n\left(1+(n-1)e^{-2\delta}\right)
            \right)
            \notag\\
            &=
            \frac{1}{D}
            -
            \frac{1+(n-1)e^{-2\delta}}{n}.
            \label{eq:normalized_variance_lower}
        \end{align}
        Finally, since $\widetilde{z}_{ij}(\omega) = z_{ij}(\omega)/a_i$, we have
        \begin{align*}
            \mathbb{V}\!\left[
                z_{ij}(\omega)
            \right]
            &=
            a_i^2
            \mathbb{V}\!\left[
                \widetilde{z}_{ij}(\omega)
            \right] \\
            &\ge
            \exp(2C)
            \mathbb{V}\!\left[
                \widetilde{z}_{ij}(\omega)
            \right].
        \end{align*}
        Therefore,
        \begin{equation*}
            \max_{1\le i,j\le n}
            \mathbb{V}\!\left[
                z_{ij}(\omega)
            \right]
            \ge
            \exp(2C)
            \max_{1\le i,j\le n}
            \mathbb{V}\!\left[
                \widetilde{z}_{ij}(\omega)
            \right].
        \end{equation*}
        Using \Cref{eq:normalized_variance_lower}, we obtain the desired lower bound:
        \begin{equation*}
            \begin{aligned}
                \max_{1\le i,j\le n}
                \mse
                \left(
                    \hat{k}_m\left(\bm{q}_i, \bm{k}_j \right)
                \right)
                &=
                \max_{1\le i,j\le n}
                \frac{1}{m}\mathbb{V}\!\left[
                    z_{ij}(\omega)
                \right] \\
                &\ge
                \frac{\exp(2C)}{m}
                \left(
                    \frac{1}{D}
                    -
                    \frac{1+(n-1)\exp(-2\delta)}{n}
                \right). 
            \end{aligned}
        \end{equation*}
    \end{proof}
\end{theorem}

Furthermore, under mild size and separation conditions, \Cref{thm:attention-map-variance_app} implies that some entries of the attention map must have RF approximation error of exponential order in $C$.
    \begin{corollary}\label{cor:attention-map-variance_app}
        If $n\ge 4D$ and $\delta \ge \frac{1}{2}\log(4D)$, then
        \begin{equation*}
            \max_{1\le i,j\le n}
            \mse
            \left(
                \hat{k}_m\left(\bm{q}_i, \bm{k}_j \right)
            \right)
            =
            \Omega\!\left(
                \frac{\exp(2C)}{mD}
            \right).
        \end{equation*}

        \begin{proof}
            From $n\ge 4D$ and $\delta\ge \frac{1}{2}\log(4D)$, we obtain
            \begin{equation*}
                \frac{1}{D} - \frac{1}{n} - \left(1-\frac{1}{n}\right)\exp(-2\delta)
                \ge
                \frac{1}{D} - \frac{1}{n} - \exp(-2\delta)
                \ge
                \frac{1}{D} - \frac{1}{4D} - \frac{1}{4D}
                =
                \frac{1}{2D}.
            \end{equation*}
            Substituting this result into the lower bound in \Cref{thm:attention-map-variance_app}, we obtain
            \begin{equation*}
                \max_{1\le i,j\le n}
                \mse
                \left(
                    \hat{k}_m\left(\bm{q}_i, \bm{k}_j \right)
                \right)
                =
                \Omega\!\left(
                    \frac{\exp(2C)}{mD}
                \right).
            \end{equation*}
        \end{proof}
    \end{corollary}
    We leave the implications of this lower bound for the attention output to future work.

%% file: a_1_experimental_settings.tex
\section{Experimental Details}\label{sec:experimental-details}

    \subsection{Synthetic Evaluation}
        We evaluate TrigRF, PosRF, GERF, and ADERF with $D=1$ and $m=1$~\citep{rff,performer,chefs_random_table,DERF}.
        For each $R$, we generate a fitting set (for GERF and ADERF) and an evaluation set, each containing $4{,}096$ query--key pairs.
        To sample a pair, we independently draw $\bm{u}_q,\bm{u}_k\sim\mathcal{N}(\bm{0},\bm{I}_2)$ and $r_q,r_k\sim U[0,R]$, and set
            $\bm{q}
            =
            r_q\frac{\bm{u}_q}{\|\bm{u}_q\|},
            \bm{k}
            =
            r_k\frac{\bm{u}_k}{\|\bm{u}_k\|}.$
        For each evaluation pair, we compute the analytical variance of the single-sample estimator and report the largest value among the $4{,}096$ pairs.

    \subsection{Attention-Map Evaluation}\label{subsec:exp_detail_attention_map_evaluation}
        We use Qwen3-4B, Qwen3-8B, and Qwen3-14B~\citep{qwen3} on WikiText-2~\citep{wikitext}.
        For each model, we use $32$ sequences of length $32$.
        For each input, layer, and head, we exhaustively search for query--key submatrices of size $n=8$ satisfying the assumption in \Cref{thm:attention-map-variance_app}.
        As a result, there are $1{,}166{,}803{,}110$ candidate submatrices per sequence under causal attention.
        We evaluate S-TrigRF, S-PosRF, GERF, and ADERF.
        The GERF and ADERF parameters are fitted separately for each layer--head pair using the training split of WikiText-2.
        The fitting set contains $512$ sequences of length $1{,}024$.
        We estimate the required parameters from the query and key vectors after applying rotary position embeddings (RoPE).
        Since GERF and ADERF constructions are defined as scalar feature functions (\ie, $D=1$), we employ equivalent $D=2$ representations for fair comparison.
        Given scalar features $f$ and $g$, we define
        \begin{equation*} 
            \bm{f}(\bm{q};\omega)
            :={}
            \frac{1}{\sqrt{2}}
            \begin{pmatrix}
                f(\bm{q};\omega) \\
                f(\bm{q};\omega)
            \end{pmatrix},
            \qquad
            \bm{g}(\bm{k};\omega)
            :={}
            \frac{1}{\sqrt{2}}
            \begin{pmatrix}
                g(\bm{k};\omega) \\
                g(\bm{k};\omega)
            \end{pmatrix}.
        \end{equation*}
        Since their inner product equals $f(\bm{q};\omega)g(\bm{k};\omega)$, this representation leaves both the estimator and its MSE unchanged.

    \subsection{Evaluation of Correlations}
        We use Qwen3-8B and $1{,}024$ sequences of length $16$ from WikiText-2.
        For each sequence, we take the final query and its 16 causal keys as one attention row.
        We employ S-PosRF, GERF, and ADERF with $m=1$.
        GERF and ADERF are fitted for each head using the same procedure as described in \Cref{subsec:exp_detail_attention_map_evaluation}.
        For each attention row, we conduct $8{,}192$ independent trials and calculate the empirical MSE from them.
        For each RF construction, we compute the Spearman correlation between the row-wise MSEs of the exponential-kernel estimates and the normalized attention weights, using all attention rows across all sequences, layers, and heads.

    \subsection{Evaluation of Training-Free Linearization on Downstream Tasks}
        We evaluate the zero-shot accuracy using Qwen3-4B and Qwen3-8B on three tasks: MMLU, BoolQ, and CommonsenseQA~\citep{mmlu,boolq,commonsenseqa}.
        For the evaluation, we use the Language Model Evaluation Harness~\citep{lm_evaluation_harness}.
        We employ S-PosRF and ADERF with $m=128$ for attention linearization.
        We fit ADERF using the same procedure as described in \Cref{subsec:exp_detail_attention_map_evaluation}.
        We treat only the last input token as the suffix in training-free hybrid decoding~\citep{exact_conversion}.
        For all evaluations except the baseline, we perform five runs and report the mean and standard deviation.

%% file: a_3_additional_experiments.tex
\section{Additional Experimental Results}\label{app:additional_exps}
    Here, we present additional experimental results, including the statistics for the attention-map experiments in \Cref{subsec:empirical_varification} and downstream results for Qwen3-4B.

    \begin{table}[h]
        \centering
        \caption{
            Counts and percentages of candidate submatrices satisfying \Cref{ass:distinct-maximizing-columns} across 32 sequences for each head shown in \Cref{fig:attention_map_verification}. 
            }
        \begin{tabular}{lccrr}
            \hline
            Model & Layer & Head & \# of Valid Submatrices & \% of Valid Submatrices \\
            \hline
            \multirow{2}{*}{Qwen3-4B}
                & $13$ & $13$ & $2{,}660{,}885$ & $7.1 \times 10^{-3}$ \\
                & $32$ & $29$ & $9{,}164{,}369$ & $2.5 \times 10^{-2}$ \\
            \hline
            \multirow{2}{*}{Qwen3-8B}
                &  $3$ &  $3$ & $3{,}360{,}338$ & $9.0 \times 10^{-3}$ \\
                & $34$ & $30$ & $877{,}122$ & $2.3 \times 10^{-3}$ \\
            \hline
            \multirow{2}{*}{Qwen3-14B}
                & $24$ &  $5$ & $2{,}040{,}194$ & $5.5 \times 10^{-3}$  \\
                & $28$ & $33$ & $8{,}936{,}665$ & $2.4 \times 10^{-2}$ \\
            \hline
        \end{tabular}
    \end{table}

    \begin{figure*}[h]
        \centering
        \begin{minipage}[t]{0.33\textwidth}
            \centering

            \begin{subfigure}[t]{\linewidth}
                \centering
                \includegraphics[width=\linewidth]{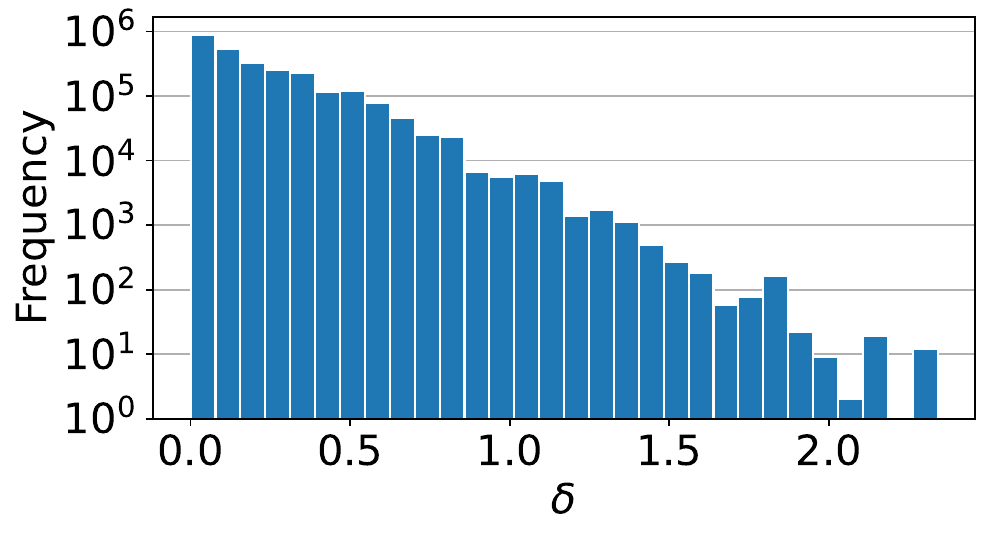}
                \vspace{-3.5ex}
                \caption{L13H13 of Qwen3-4B}
                \vspace{1ex}
            \end{subfigure}
            
            \begin{subfigure}[t]{\linewidth}
                \centering
                \includegraphics[width=\linewidth]{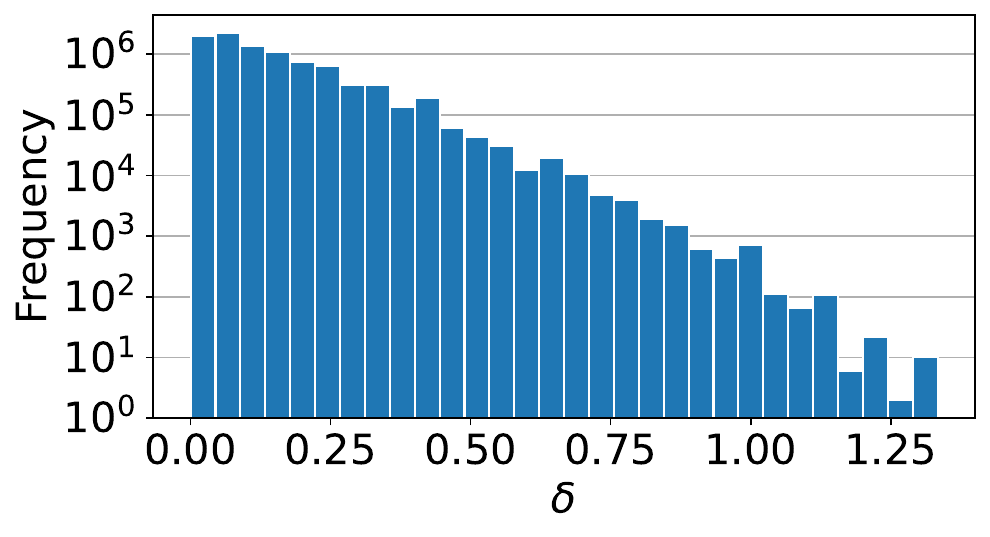}
                \vspace{-3.5ex}
                \caption{L32H29 of Qwen3-4B}
            \end{subfigure}
        \end{minipage}
        \hfill
        \begin{minipage}[t]{0.33\textwidth}
            \centering

            \begin{subfigure}[t]{\linewidth}
                \centering
                \includegraphics[width=\linewidth]{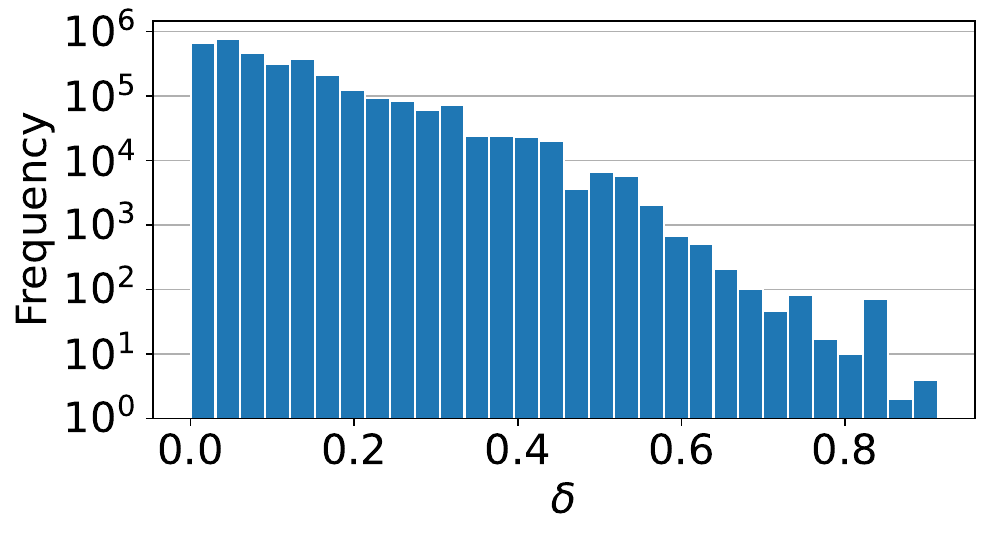}
                \vspace{-3.5ex}
                \caption{L3H3 of Qwen3-8B}
                \vspace{1ex}
            \end{subfigure}
            
            \begin{subfigure}[t]{\linewidth}
                \centering
                \includegraphics[width=\linewidth]{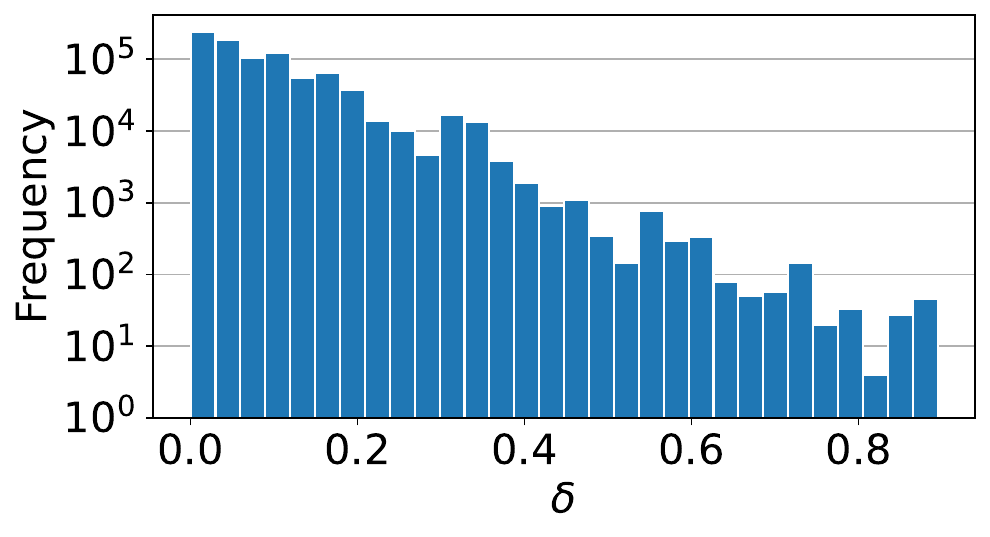}
                \vspace{-3ex}
                \caption{L34H30 of Qwen3-8B}
            \end{subfigure}
        \end{minipage}
        \hfill
        \begin{minipage}[t]{0.33\textwidth}
            \centering

            \begin{subfigure}[t]{\linewidth}
                \centering
                \includegraphics[width=\linewidth]{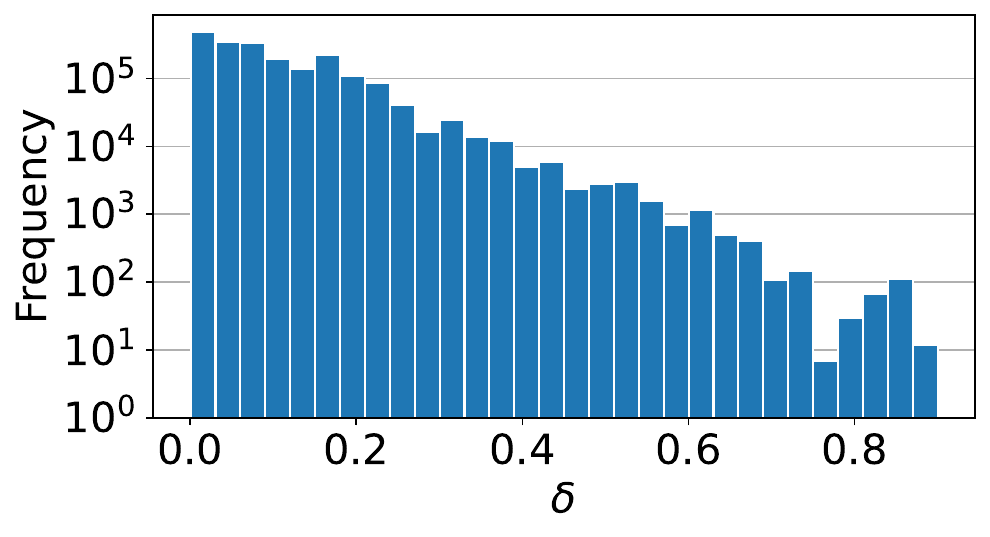}
                \vspace{-3.5ex}
                \caption{L24H5 of Qwen3-14B}
                \vspace{1ex}
            \end{subfigure}
            
            \begin{subfigure}[t]{\linewidth}
                \centering
                \includegraphics[width=\linewidth]{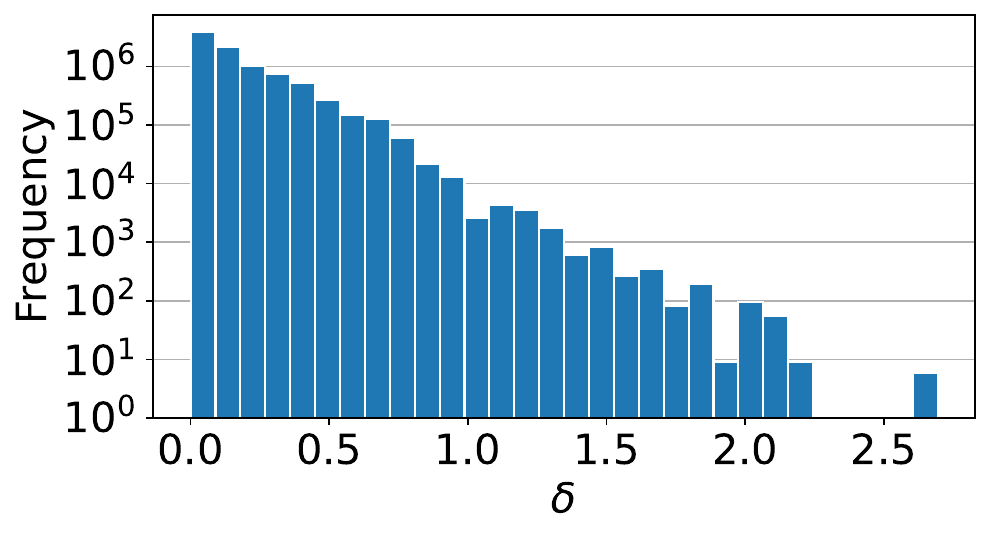}
                \vspace{-3.5ex}
                \caption{L28H33 of Qwen3-14B}
            \end{subfigure}
        \end{minipage}

        \caption{
            Distributions of the score margin $\delta$ among submatrices satisfying \Cref{ass:distinct-maximizing-columns} for each head shown in \Cref{fig:attention_map_verification}.
        }
    \end{figure*}

\begin{figure*}[h]
    \centering
    \begin{subfigure}[t]{0.33\textwidth}
        \centering
        \includegraphics[width=\linewidth]{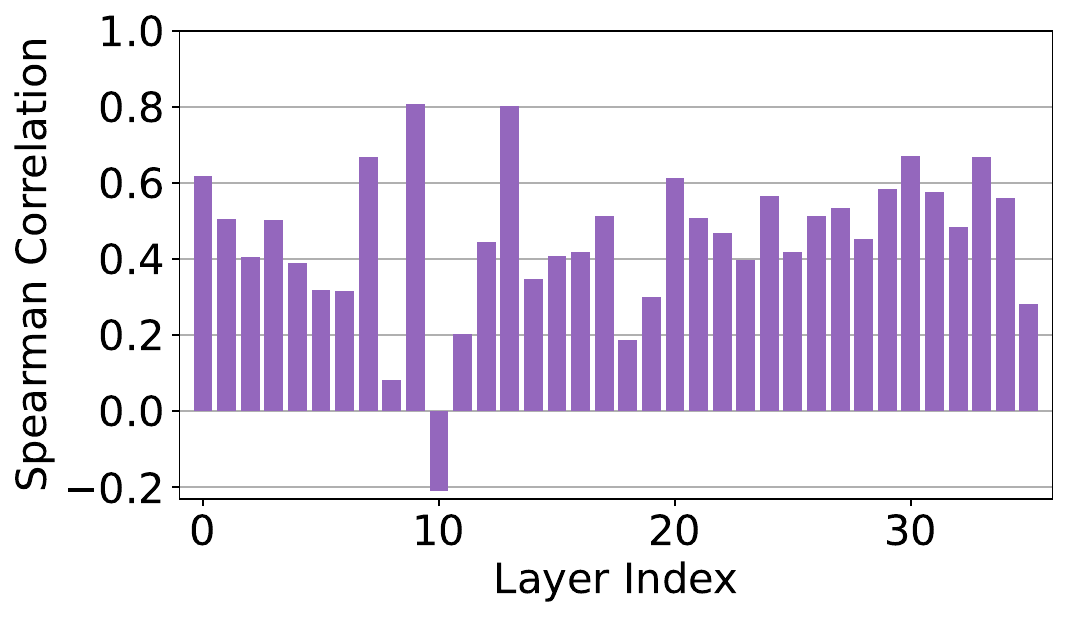}
        \vspace{-3ex}
        \caption{S-PosRF}
    \end{subfigure}
    \hfill
    \begin{subfigure}[t]{0.33\textwidth}
        \centering
        \includegraphics[width=\linewidth]{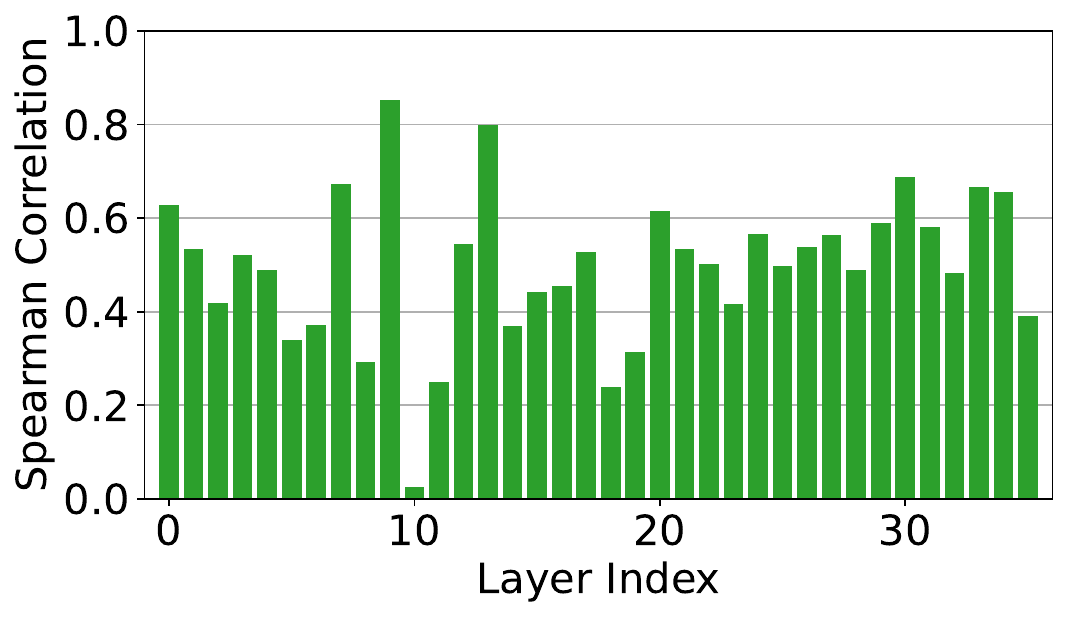}
        \vspace{-3ex}
        \caption{GERF}
    \end{subfigure}
    \hfill
    \begin{subfigure}[t]{0.33\textwidth}
        \centering
        \includegraphics[width=\linewidth]{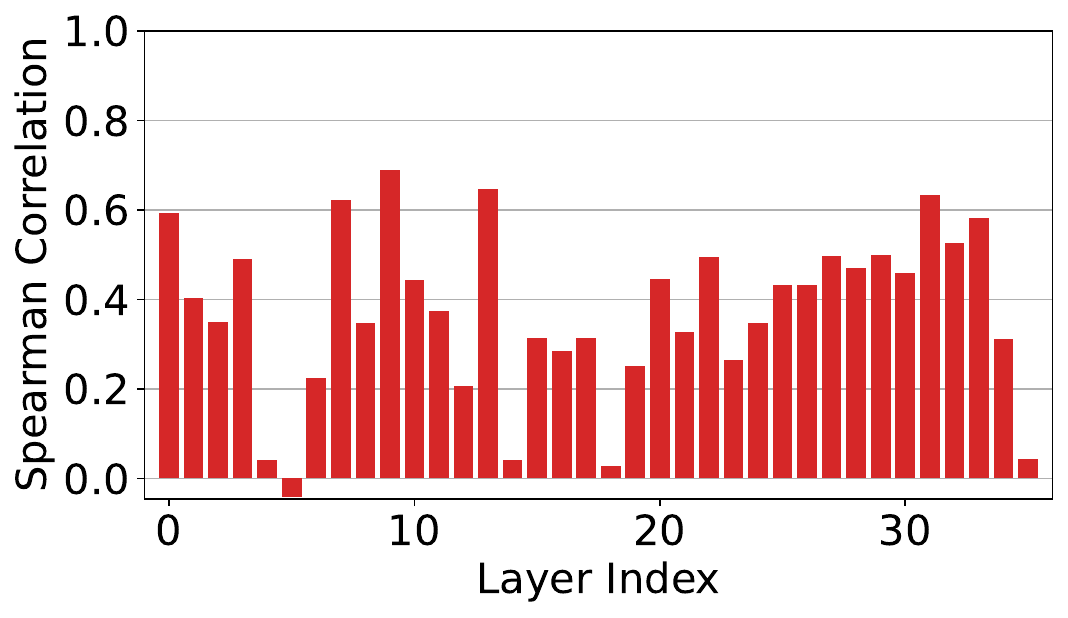}
        \vspace{-3ex}
        \caption{ADERF}
    \end{subfigure}
    \caption{
        Layer-wise Spearman correlations between row-wise exponential-kernel MSE and normalized-attention MSE in Qwen3-8B. 
        For each RF construction, most layers exhibit at least a moderate positive correlation.
    }
\end{figure*}

\begin{figure*}[h]
    \centering

    \includegraphics[width=0.85\textwidth]{figs/error_bar_legend.pdf}

    \vspace{0.25ex}

    \begin{subfigure}[t]{0.33\textwidth}
        \centering
        \includegraphics[width=\linewidth]{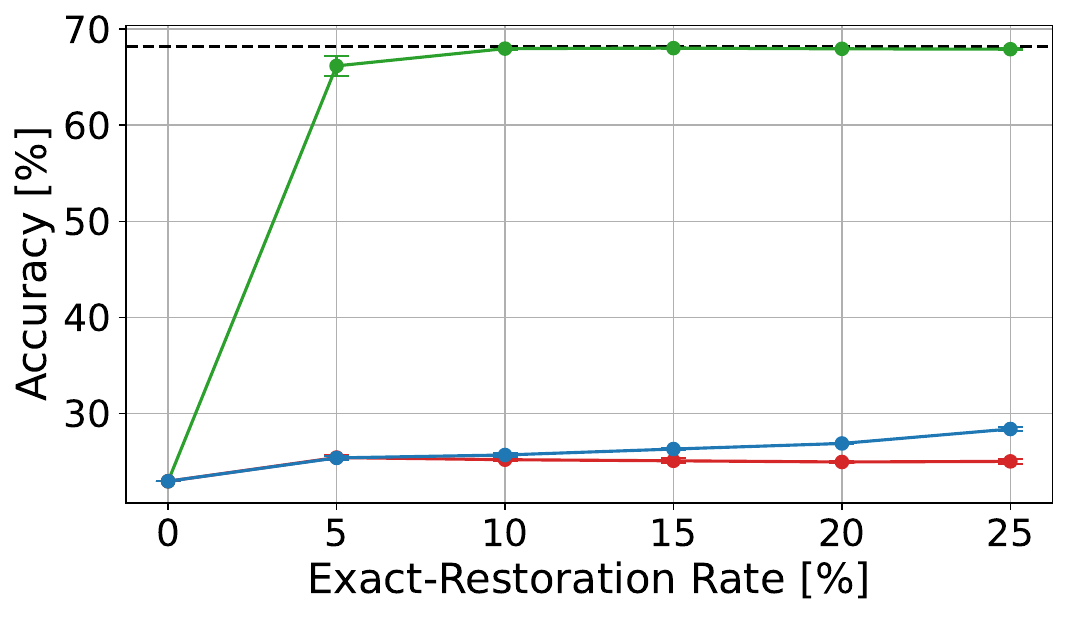}
    \end{subfigure}
    \hfill
    \begin{subfigure}[t]{0.33\textwidth}
        \centering
        \includegraphics[width=\linewidth]{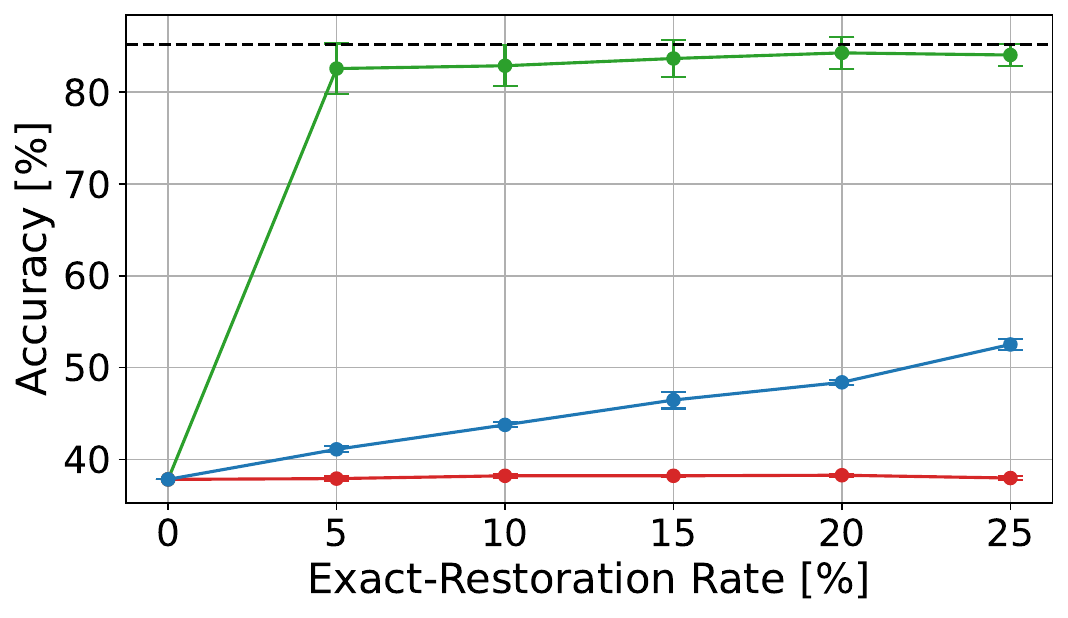}
    \end{subfigure}
    \hfill
    \begin{subfigure}[t]{0.33\textwidth}
        \centering
        \includegraphics[width=\linewidth]{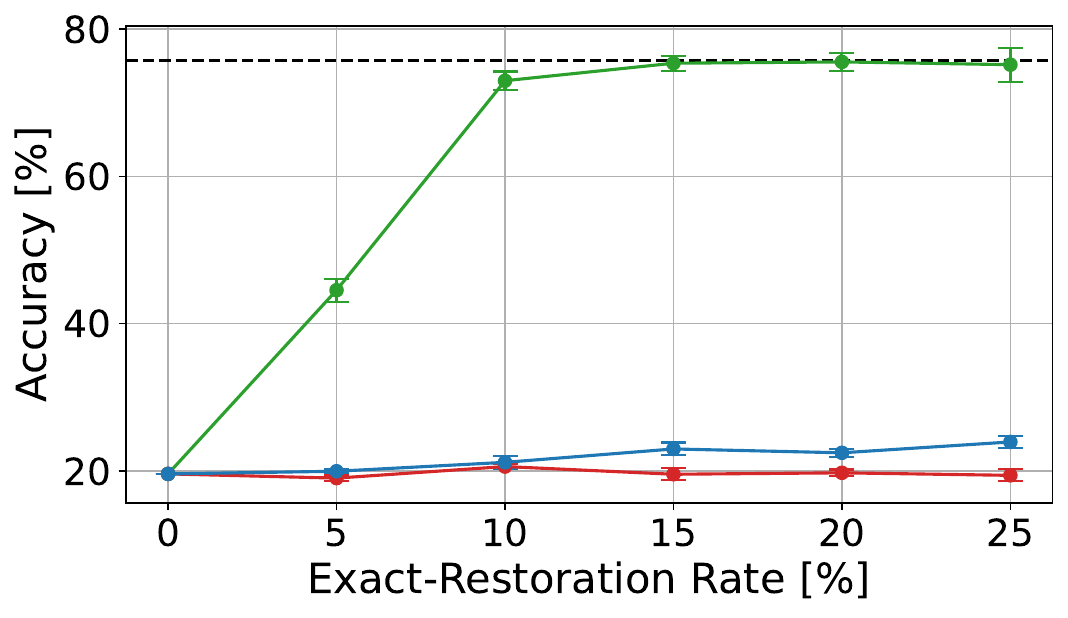}
    \end{subfigure}
    \hfill
    \begin{subfigure}[t]{0.33\textwidth}
        \centering
        \includegraphics[width=\linewidth]{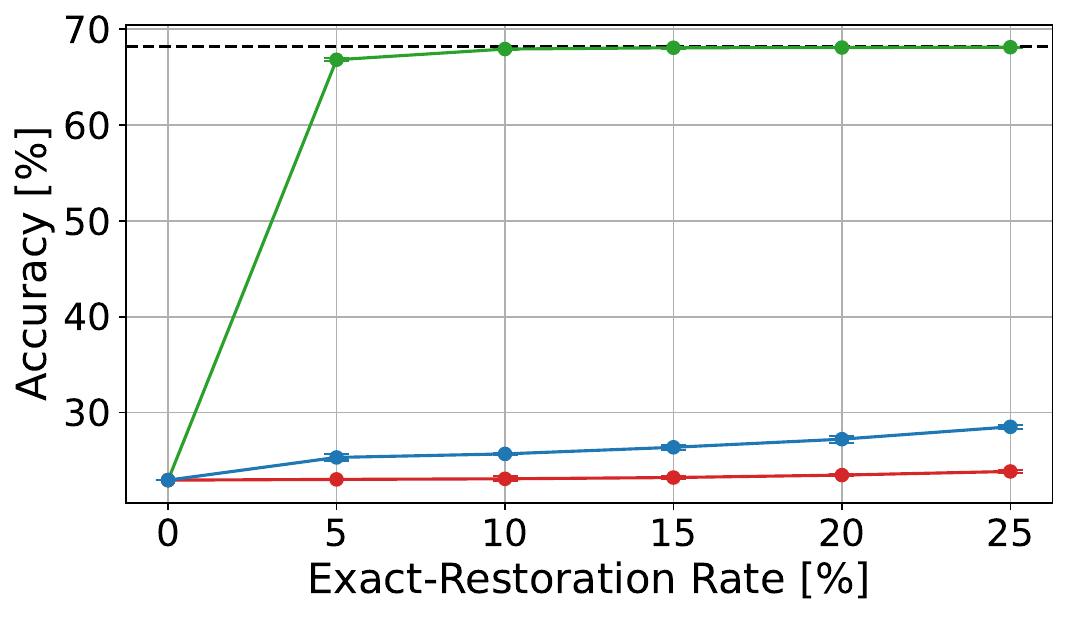}
        \caption{MMLU}
    \end{subfigure}
    \hfill
    \begin{subfigure}[t]{0.33\textwidth}
        \centering
        \includegraphics[width=\linewidth]{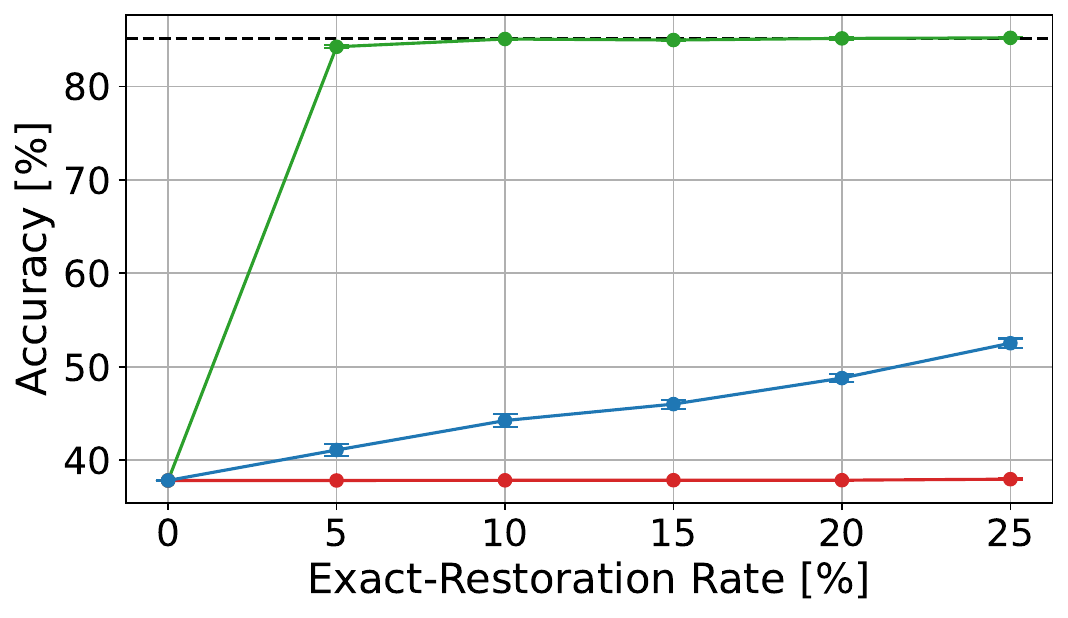}
        \caption{BoolQ}
    \end{subfigure}
    \hfill
    \begin{subfigure}[t]{0.33\textwidth}
        \centering
        \includegraphics[width=\linewidth]{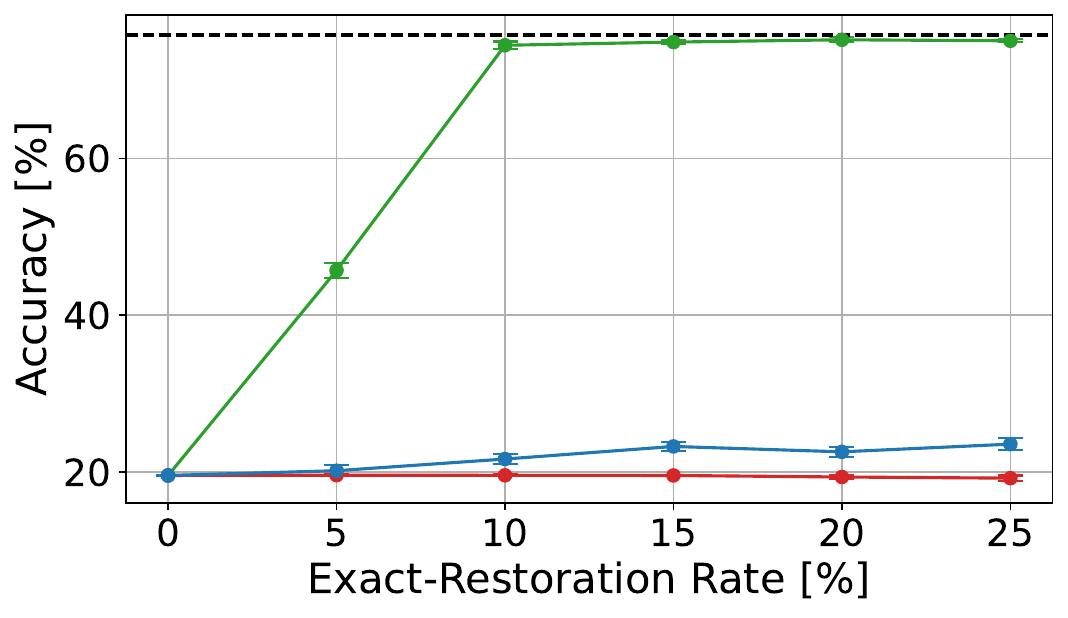}
        \caption{CommonsenseQA}
    \end{subfigure}
    \caption{
        Zero-shot accuracy of Qwen3-4B after training-free hybrid decoding with S-PosRF (top) and ADERF (bottom).
        As with Qwen3-8B (\Cref{fig:downstream_conversion}), restoring large-MSE pairs achieves the highest accuracy among the three restoration strategies.
    }
\end{figure*}